\documentclass[letterpaper]{article} 
\usepackage[draft]{aaai2027}  

\usepackage[hyphens]{url}  
\usepackage{graphicx} 
\usepackage{natbib}  
\usepackage{caption} 
\usepackage{algorithm}
\usepackage{algorithmic}

\usepackage{newfloat}
\usepackage{listings}
\DeclareCaptionStyle{ruled}{labelfont=normalfont,labelsep=colon,strut=off} 
\floatstyle{ruled}
\newfloat{listing}{tb}{lst}{}
\floatname{listing}{Listing}

\usepackage{booktabs}

\usepackage{amsfonts,amsmath,amssymb,mathtools,dsfont}
\usepackage{amsthm}
\usepackage{cleveref}
\usepackage{algorithm}
\usepackage{algorithmic}
\usepackage{subcaption}
\usepackage{tikz}
\usetikzlibrary{arrows.meta,positioning}

\crefname{assumption}{assumption}{assumptions}
\Crefname{assumption}{Assumption}{Assumptions}

\title{Causal Effect Identifiability in Linear Structural Causal Models with Cycles}
\author{
    Arefe Boushehrian\textsuperscript{\rm 1},
    Saber Salehkaleybar\textsuperscript{\rm 2},
    Negar Kiyavash\textsuperscript{\rm 1}
}
\affiliations{
    \textsuperscript{\rm 1}College of Management of Technology, EPFL, Switzerland\\
    \textsuperscript{\rm 2}Leiden Institute of Advanced Computer Science (LIACS), Leiden University, Netherlands\\
    arefe.boushehrian@epfl.ch, s.salehkaleybar@liacs.leidenuniv.nl, negar.kiyavash@epfl.ch

}

\newtheorem{theorem}{Theorem}

\newtheorem{remark}{Remark}

\newtheorem{lemma}{Lemma}

\newtheorem{proposition}{Proposition}

\newtheorem{definition}{Definition}
\newtheorem{assumption}{Assumption}

\begin{document}

\maketitle

\begin{abstract}
We study the identifiability of direct causal effects from observational data in linear structural causal models with directed cycles. Whereas most existing identifiability results focus on acyclic models, this work addresses the cyclic setting. We first consider fully observed models with independent, non-Gaussian exogenous noises. We establish necessary and sufficient graphical conditions for global identifiability and provide a complete characterization of the direct causal effects that remain identifiable when the full model is not. 
We then extend our analysis to models with latent variables.
We derive 
sufficient conditions for generic identifiability and characterize the identifiable direct causal effects. Finally, for Gaussian models, we show that even a single directed cycle generically results in non-identifiability. 
In particular, outside a measure-zero parameter set, infinitely many distinct edge-weight assignments with the same graph structure induce the same observational distribution under suitable choices of the noise variances.
\end{abstract}

\section{Introduction}
\label{sec: intro}

Understanding how a system responds to an intervention is a central objective in many scientific and decision-making domains, including medicine \citep{sanchez2022causal,michoel2023causal}, policy evaluation \citep{athey2017state}, economics \citep{card2000minimum}, epidemiology \citep{robins2000marginal}, and finance \citep{de2023causal}. 
Randomized experiments provide the most direct way to answer such questions, but they are often prohibitively expensive, technically infeasible, or ethically impermissible. 
Consequently, causal effects must frequently be inferred from observational data. 
To tackle such situations, additional assumptions on the underlying causal system are required. 
The field of causal inference seeks to formalize these assumptions and determine which causal effects can be identified from observational data. 
This question is nontrivial because two causal models may induce the same observational distribution while predicting different responses to intervention.

A classical approach in causal inference represents the data-generating process by structural equation models (SEMs) associated with a directed acyclic graph \citep{pearl2009causality}. 
In general graphical models, causal effects can sometimes be identified through graphical criteria and the rules of do-calculus \citep{pearl2009causality}. 
For semi-Markovian models with latent confounding, the identification algorithm of \citet{shpitser2006identification} provides a systematic procedure for determining whether an interventional distribution is identifiable. 
These results are nonparametric, but their conclusions depend crucially on the assumed acyclic graphical structure.

Stronger identification results become possible under parametric assumptions. 
Among parametric structural causal models, linear models are particularly well studied and serve as a foundational abstraction across many scientific disciplines.
They offer simple qualitative interpretations of causal relationships and can often be learned reliably with moderate sample sizes \citep{pe2011principles}.
In the classical acyclic setting, a linear structural causal model with independent Gaussian noises is fully characterized
by its covariance matrix, while the underlying causal DAG
is generally identifiable only up to its Markov equivalence class \citep{spirtes2000causation,pearl2009causality,ghassami2020characterizing,verma2022equivalence}. 
The linear non-Gaussian acyclic model (LiNGAM) instead assumes independent non-Gaussian exogenous noises. 
Under causal sufficiency, this asymmetry allows independent component analysis (ICA) \cite{HYVARINEN2000ica} to recover the entire acyclic causal structure and all of its edge coefficients \cite{shimizu06icalingam}. 
Thus, in the fully observed LiNGAM setting, all direct causal effects are identifiable from the observational distribution.

The presence of latent variables makes the problem substantially more difficult. 
In latent-variable LiNGAM models, 
the observed variables can be written as a linear combination of exogenous noises corresponding to observed and latent variables. 
Therefore, the problem can be formulated as an overcomplete ICA.
Early work characterized observationally compatible causal models and provided structural conditions under which all causal effects can be recovered \citep{hoyer2008estimation,salehkaleybar2020ivlingam}. 
More recently, graphical conditions have been developed to determine which individual direct and total causal effects remain identifiable, even when the entire model is not \cite{tramontano2024causalidentification}. 
These developments, however, assume that the underlying causal graph is acyclic.

Acyclicity is often a restrictive modeling assumption.
Feedback loops naturally arise in biological regulatory networks \citep{benito2007transcriptional}, economic systems \citep{haavelmo1943statistical}, control systems \citep{mason1953feedback}, and other processes observed at equilibrium \citep{mooij2013cycliccausaldiscoverycontinuous}. 
Several works have studied causal discovery, Markov equivalence, and distributional equivalence for cyclic models \cite{spirtes1994conditional,lacerdo2008discovery,ghassami2020characterizing}. 
In particular, the presence of cycles is known to introduce observational equivalences that do not occur in DAGs. 
Nevertheless, existing results \cite{spirtes1994conditional,lacerdo2008discovery,ghassami2020characterizing,sharifian2026near,dai2026distributional} primarily concern the recovery or equivalence of causal structures rather than the identifiability of individual causal effects when the cyclic graph structure is known. 
\citet{ferreira2024identifiability} study direct effects when a dynamic SCM is represented by a summary graph, while \citet{dai2024local} study which local structures and causal strengths can be recovered from a target variable's Markov blanket.
To the best of our knowledge, there is no graphical characterization of which direct causal effects are identifiable in linear structural causal models with cycles. 

Our main contributions are as follows:
\begin{itemize}
    \item We consider fully observed linear models with independent non-Gaussian exogenous noises and a known causal graph that may contain directed cycles. 
    We derive necessary and sufficient graphical conditions for global identifiability of all direct causal effects. 
    When the full model is not identifiable, we further characterize which direct causal effects are identifiable.

    \item We extend the analysis to non-Gaussian models with latent variables with no observed parents. 
    We identify two 
    distinct sources of ambiguity: the indistinguishability of observed and
    latent noise components and nontrivial permutations among observed components.
    In \Cref{thm: identifiability of latent non-gaussian case}, we provide graphical conditions ruling out these two
    sources of ambiguity that are 
    sufficient
    for generic identifiability in the sense of \Cref{def: identifiability}.
    Moreover, we characterize the individual direct causal effects that can remain identifiable even when the 
    proposed conditions are not satisfied.

    \item We study fully observed linear Gaussian models and show that even a single directed cycle is generically non-identifiable. 
    We also explicitly characterize all alternative edge-weight assignments that can produce the same observational distribution under suitable choices of the noise covariances of both models, and show that there are infinitely many such alternatives for almost every weighted adjacency matrix.
\end{itemize}

The remainder of the paper is organized as follows.
\Cref{sec: related work} reviews the relevant literature on causal-effect identification and cyclic causal models. 
\Cref{sec: problem setup} introduces the model, notation, assumptions, and notions of identifiability. 
\Cref{sec: non_latent non_gaussian case,sec: latent non_gaussian case} present our results for non-Gaussian models. 
\Cref{sec: gaussian case} studies the failure of identifiability in cyclic Gaussian models. 
We conclude with a discussion of the main implications and directions for future work. 
All proofs and illustration of the graphical conditions
of Theorems~\ref{thm: identifiability of non-latent non-gaussian case}-\ref{thm: individual identifiability of latent non-gaussian case} through worked examples are deferred to the Supplementary Material.

\section{Related Work}
\label{sec: related work}

The classical causal-identification literature asks whether an interventional distribution can be uniquely recovered from available observational or interventional distributions. 
Pearl's do-calculus and the ID algorithm provide sound and complete procedures for this problem in acyclic models with latent confounding \cite{tian2002general,shpitser2006identification,pearl2009causality}.
Subsequent work extended this framework to settings where experiments are available only on a restricted set of variables, where arbitrary collections of interventional distributions are available, and where the target is a conditional causal effect
\cite{bareinboim2012surrogate,kivva2022revisiting,kivva2023identifiability}. 
Related work also considers the design of additional interventions required to make a target effect identifiable \cite{akbari2022minimum}. 
These results are nonparametric and exploit graphical restrictions rather than specific functional forms. 
Our work instead imposes linear structural equations and distributional assumptions on the exogenous noises, and studies how directed cycles alter the identifiability of individual causal coefficients.

In linear Gaussian structural equation models with acyclic graphs, edge coefficients may be identified from the observational covariance matrix using instrumental variables and graphical criteria such as the half-trek criterion \cite{brito2002generalized,foygel2012half}.
At the level of individual coefficients, \citet{weihs2018determinantal} derives determinantal identification formulas and an edgewise extension of the half-trek criterion for acyclic models.
In contrast, our Gaussian analysis considers a known directed graph that may contain cycles, with independent disturbances, and shows that even a single directed cycle generically admits infinitely many observationally equivalent edge-weight assignments.

Non-Gaussianity can considerably strengthen identification in linear structural models. 
In the fully observed acyclic setting, the LiNGAM result of \citet{shimizu06icalingam} uses independent component analysis to identify the causal order, graph, and all edge coefficients from the observational distribution. 
In the presence of latent variables, however, the observed vector follows an overcomplete ICA model, and the mixing matrix is generally identified only up to ambiguities involving the latent and observed components. 
\citet{hoyer2008estimation} introduced a canonical representation of lvLiNGAM models and characterized observationally compatible models.
\citet{salehkaleybar2020ivlingam} subsequently showed that, although causal effects need not be uniquely identifiable under non-Gaussianity and faithfulness alone, the causal order among observed variables and the complete set of observationally compatible causal effects can be recovered efficiently. 
They also derived structural conditions under which all effects are uniquely identified. 
Related work gives conditions for identifying the entire latent-variable structure under alternative structural assumptions, using, for example, cumulants, rank constraints, or independent-noise conditions \cite{adams2021identification,yang2022causal,wang2023causal,xie2024generalized}.

Most closely related to our work, \citet{tramontano2024causalidentification} gives necessary and sufficient graphical conditions for the generic identifiability of individual direct and total causal effects in acyclic lvLiNGAM models, both
when the causal graph is known and when it is unknown. 
Our work considers the corresponding effect-identification problem in cyclic graphs.
This extension is not obtained by simply removing the acyclicity assumption. 
In an acyclic model, causal ordering restricts the admissible permutations of the ICA components, and latent variables can be reduced to a canonical representation in which they are root nodes. 
With feedback, certain observed variables within the same strongly connected component may admit nontrivial permutations.
When latent variables have no observed parents, we give sufficient characterization for these new obstructions and determine which direct causal effects remain identifiable despite them.

Several recent works exploit higher-order moments to identify and estimate causal effects in particular confounded linear non-Gaussian models. 
These include cross-moment and cumulant methods for proxy-variable and underspecified instrumental-variable settings, as well as methods that exploit heterogeneity across environments \cite{kivva2023cross,tramontano2025causal,kivva2025causal}. 
Related work uses higher-order cumulants and independent component analysis to identify causal structures and causal directions in models with latent variables
\cite{cai2023causal,chen2024identification,li2024causal,chen2025identificationcausaldirectionarbitrary,xia2026conditional}.
These works provide identification results and practical methods for specific acyclic settings. 
In contrast, we seek graphical conditions for effect identification in general known cyclic graphs.

Prior work on cyclic models has primarily focused on causal discovery and observational equivalence.
\citet{lacerdo2008discovery} extended ICA-based discovery to fully observed linear non-Gaussian cyclic models, while \citet{ghassami2020characterizing} characterized distributional equivalence in linear Gaussian cyclic and
acyclic graphs. 
More recent work studies interventional recovery and distributional equivalence in non-Gaussian cyclic models, including models with latent variables \cite{sharifian2026near,dai2026distributional}.
These works aim to recover a graph or an equivalence class of graphs.
We instead assume that the graph is known and characterize which individual direct causal effects are invariant across observationally equivalent parameterizations.

\section{Problem Setup}
\label{sec: problem setup}

\subsection{Notation}

For any positive integer $p$, we write
\begin{equation*}
    [p] := \{1,\ldots,p\}.
\end{equation*}

A directed graph is denoted by $\mathcal{G} = (\mathcal{V}, \mathrm{E})$, where $\mathcal{V} := \{1, \cdots, p\}$ is the set of nodes and $\mathrm{E} \subseteq \{ (i, j) \mid i,j \in \mathcal{V}, i \neq j \}$ is the set of directed edges.
We write $i \rightarrow j \in \mathcal{G}$ if and only if $(i, j) \in \mathrm{E}$. 
Although $\mathcal{G}$ may contain directed cycles,
we assume without loss of generality that it contains no self-loops, since any self-loop can be removed by rescaling the corresponding structural equation and its exogenous noise \citep{lacerdo2008discovery}.

A directed path from $i$ to $j$ in $\mathcal{G}$ is a sequence of nodes $v_1 = i, \cdots, v_k = j$ such that $v_s \rightarrow v_{s+1} \in \mathcal{G}$ for $s \in \{1, \cdots, k-1\}$.
If there exists a directed path from $i$ to $j$, we write $i \leadsto j \in \mathcal{G}$ and say that $i$ has a causal path to $j$.
By convention, every node has a causal path of length zero to itself.
A cycle is a directed path of positive length from a node back to itself.

If $i \rightarrow j \in \mathcal{G}$, then $i$ is called a parent of $j$ and $j$ is called a child of $i$.
Similarly, if $i \leadsto j \in \mathcal{G}$, then $i$ is called an ancestor of $j$, and $j$ is called a descendant of $i$.
The sets of parents, children, ancestors, and descendants of a node $i$ are denoted by $\mathrm{pa}(i)$, $\mathrm{ch}(i)$, $\mathrm{an}(i)$, and $\mathrm{de}(i)$, respectively.
We refer to $\mathrm{pa}(i)\cup\{i\}$ as the augmented parent set of $i$.

We distinguish observed and latent variables by partitioning the node set into $\mathcal{O}$ and $\mathcal{L}$, respectively, where $\mathcal{V} = \mathcal{O} \cup \mathcal{L}$, $\vert \mathcal{O} \vert = p_o$, and $\vert \mathcal{L} \vert = p_l$.
For any node $i$, we denote its set of observed descendants by $\mathrm{de}_o (i) = (\mathrm{de}(i) \cup \{i\}) \cap \mathcal{O}$.

A latent path from $i$ to $j$ in $\mathcal{G}$ is a directed path $v_1 = i, \cdots, v_k = j$ for $k \geq 2$ such that every internal node is latent; that is $v_s \in \mathcal{L}$ for every $s \in \{2, \cdots, k-1\}$.
When $k=2$, this condition is vacuously satisfied for $i \rightarrow j \in \mathcal{G}$.
If there exists a latent path from $i$ to $j$, we write $i \stackrel{\textit{latent}}{\leadsto} j \in \mathcal{G}$.

A subset $\mathcal{C} \subseteq \mathcal{V}$ is called a \emph{strongly connected component} of $\mathcal{G}$ if every pair of nodes $i,j \in \mathcal{C}$ is mutually reachable; that is,
\begin{equation*}
    i \leadsto j
    \quad\text{and}\quad
    j \leadsto i,
\end{equation*}
and $\mathcal{C}$ is maximal with respect to this property.
The strongly connected components of $\mathcal{G}$ form a partition of $V$.

The condensation graph of $\mathcal{G}$ is the directed graph whose nodes are the strongly connected components of $\mathcal{G}$, with an edge from one component to another if there is a directed edge in $\mathcal{G}$ between nodes in the corresponding components. 
The condensation graph is acyclic.

Matrices and vectors are denoted in boldface. 
For a matrix $\mathbf{X}\in\mathbb{R}^{m\times n}$, its $(i,j)$-th entry is denoted by $\mathbf{X}_{i,j}$, its $i$-th row by $\mathbf{X}_{i,:}$, and its $j$-th column by $\mathbf{X}_{:,j}$.
For a vector $\mathbf{x}$, we define its support as
\begin{equation*}
    \operatorname{supp}(\mathbf{x})
    := \{i : \mathbf{x}_i \neq 0\}.
\end{equation*}
The support of a matrix $\mathbf{X}$ is defined as
\begin{equation*}
    \operatorname{supp}(\mathbf{X})
    := \{(i,j) \in[m]\times[n] :
    \mathbf{X}_{i,j}\neq 0\}.
\end{equation*}
In particular, the supports of the $i$-th row and the $j$-th column of $\mathbf{X}$ are denoted by $\operatorname{supp}(\mathbf{X}_{i,:})$ and $\operatorname{supp}(\mathbf{X}_{:,j})$, respectively.
For index sets $I$ and $J$, we denote by $\mathbf{X}_{I, J}$ the submatrix of $\mathbf{X}$ containing the rows indexed by $I$ and the columns indexed by $J$.
For a permutation $\sigma$, we denote the corresponding permutation matrix by $\mathbf{P}_{\sigma}$.

The weighted adjacency matrix of $\mathcal{G}$ is denoted by $\mathbf{A}$, with $\mathbf{A}_{i, j} \neq 0$ if and only if $j \rightarrow i \in \mathcal{G}$.
A matrix is called reducible if two of its columns are linearly dependent.

\subsection{Models}

Let $\mathcal{G} = (\mathcal{V}, \mathrm{E})$ be a fixed directed graph on $p$ nodes, possibly containing cycles, and let $\mathbf{A}$ denote its corresponding weighted adjacency matrix.
Consider a random vector $\mathbf{V} = (V_1, \cdots, V_p) \in \mathbb{R}^p$ satisfying the linear structural equation model:
\begin{equation}
\label{eq: structural equation model}
    \mathbf{V} = \mathbf{A} \mathbf{V} + \mathbf{N},
\end{equation}
where $\mathbf{N}$ is the exogenous noise vector and its entries are jointly independent. 

In the Gaussian setting, the entries of $\mathbf{N}$ are assumed to be zero mean Gaussian random variables.
In the non-Gaussian setting, they are assumed to be non-Gaussian. 
Provided that $(\mathbf{I} - \mathbf{A})$ is invertible, \cref{eq: structural equation model} can equivalently be written as:
\begin{equation}
\label{eq: equivalent form of structural equation model}
    \mathbf{V} = \mathbf{B} \mathbf{N}
\end{equation}
where $\mathbf{B} := (\mathbf{I} - \mathbf{A})^{-1}$.

In the presence of latent variables, we partition $\mathbf{V}$ into $\mathbf{V}_o$ and $\mathbf{V}_l$, where $\mathbf{V}_o \in \mathbb{R}^{p_o}$ and $\mathbf{V}_l \in \mathbb{R}^{p_l}$ correspond to the observed and latent nodes, respectively. 
Accordingly, \cref{eq: structural equation model} can be rewritten as:
\begin{equation}
\label{eq: structural equation latent model}
    \left[\begin{array}{c}
        \mathbf{V}_o \\
        \mathbf{V}_l
    \end{array}\right]
    =
    \left[\begin{array}{cc}
        \mathbf{A}_{o,o} & \mathbf{A}_{o,l} \\
        \mathbf{A}_{l,o} & \mathbf{A}_{l,l}
    \end{array}\right]
    \left[\begin{array}{c}
        \mathbf{V}_o \\
        \mathbf{V}_l
    \end{array}\right]
    +
    \left[\begin{array}{c}
        \mathbf{N}_o \\
        \mathbf{N}_l
    \end{array}\right].
\end{equation}

Consequently, the observed random vector satisfies:
\begin{equation}
\label{eq: equivalent form of structural equation latent model}
    \mathbf{V}_o = \mathbf{B}' \mathbf{N} 
    = 
    \left[\begin{array}{cc}
        \mathbf{B}_o & \mathbf{B}_l
    \end{array}\right]
    \left[\begin{array}{c}
        \mathbf{N}_o \\
        \mathbf{N}_l
    \end{array}\right],
\end{equation}
where $\mathbf{B}' := [(\mathbf{I} - \mathbf{A})^{-1}]_{\mathcal{O}, \mathcal{V}}$.

As shown by \citet{salehkaleybar2020ivlingam}, the matrices $\mathbf{B}_o$ and $\mathbf{B}_l$ can be expressed as:
\begin{equation}
\label{eq: B' equations}
    \mathbf{B}_o = (\mathbf{I} - \mathbf{D})^{-1}, \quad \mathbf{B}_l = (\mathbf{I} - \mathbf{D})^{-1} \mathbf{A}_{o,l}(\mathbf{I} - \mathbf{A}_{l,l})^{-1}
\end{equation}
where $\mathbf{D} = \mathbf{A}_{o,o} + \mathbf{A}_{o,l} (\mathbf{I} - \mathbf{A}_{l,l})^{-1} \mathbf{A}_{l,o}$.

Following the terminology of \citet{tramontano2024causalidentification}, we refer to the entries of $\mathbf{D}$, or equivalently to the entries of $\mathbf{A}$ in the fully observed setting, as direct causal effects.
Similarly, the entries of $\mathbf{B}'$, or of $\mathbf{B}$ in the fully observed setting, are referred to as total causal effects.

We adapt the notions of absorption, absorbability, and minimality introduced by \citet{salehkaleybar2020ivlingam} to the cyclic setting.
\begin{definition}[Absorbing]
\label{def: absorbing}
    A variable $V_i$ is said to be absorbed into a variable $V_j$ with a coefficient $\alpha\in\mathbb R$ if the exogenous noise of $V_i$ is set to zero, $N_i \leftarrow 0$, and the exogenous noise of $V_j$ is replaced by $N_j \leftarrow N_j + \alpha N_i$.
    Similarly, absorbing $V_i$ into $\emptyset$ means setting its exogenous noise to zero.
\end{definition}

\begin{definition}[Absorbability]
\label{def: absorbability}
    Let $\mathrm{P}_{\mathbf{V}_o,\alpha}$ and $\mathrm{P}'_{\mathbf{V}_o,\alpha}$ be the joint distribution of the observed variables before and after absorbing $V_i$ into $V_j$ with coefficient $\alpha$, respectively.
    We say that $V_i$ is absorbable into $V_j$ if $\mathrm{P}_{\mathbf{V}_o,\alpha} = \mathrm{P}'_{\mathbf{V}_o,\alpha}$ for some $\alpha\in\mathbb R$.
\end{definition}
When $j\in\mathcal O$ and $\mathbf B_{j,j}\ne 0$, it suffices to test $\alpha=\mathbf B_{j,i}/\mathbf B_{j,j}$.

\begin{definition}
\label{def: minimal}
    A causal graph is said to be minimal if none of its variables is absorbable.
\end{definition}


Although Theorem~8 of \citet{salehkaleybar2020ivlingam} is stated for acyclic models, its implication for fully observed models extends directly to the cyclic setting. 
Indeed, $\mathbf{B} =(\mathbf{I}-\mathbf{A})^{-1}$ is square and invertible, so none of its columns is zero or linearly dependent on another column. 
Hence, no observed variable can be absorbed into $\emptyset$ or into another observed variable, the fully observed graph $\mathcal{G}$ is necessarily minimal.

\subsection{Assumptions}

We impose the following assumptions throughout this work.

\begin{assumption}
\label{asm: structure given}
    The structure of the graph $\mathcal{G}$ is known. 
    Equivalently, the set of indices at which $\mathbf{A}$ may be non-zero is known.
\end{assumption}

\begin{assumption}
\label{asm: non-zero causal effect}
    Every directed edge in $\mathcal{G}$ corresponds to a non-zero coefficient.
    Consequently, 
    \begin{equation*}
    i \rightarrow j \in \mathcal{G} \iff \mathbf{A}_{j,i} \neq 0.
    \end{equation*}
\end{assumption}

\begin{assumption}[Faithfulness assumption]
\label{asm: faithfulness}
    Whenever there exists a causal path from node $i$ to node $j$, the corresponding total causal effect is non-zero.
    That is, $\mathbf{B}'_{j,i} \neq 0$ whenever $i \leadsto j \in \mathcal{G}$.
    In the fully observed setting, this condition reduces to $\mathbf{B}_{j,i} \neq 0$ whenever $i \leadsto j \in \mathcal{G}$.
\end{assumption}

Although Lemma~1 of \citet{salehkaleybar2020ivlingam} is stated for acyclic models, the same equivalence holds in our cyclic setting.
The absence of a directed path from $i$ to $j$ implies $\mathbf{B}'_{j,i}=0$, while, whenever such a path exists, \Cref{asm: faithfulness} prevents cancellation of its total effect. 
Hence, for any observed nodes $i,j\in\mathcal O$,
\begin{equation*}
    \mathbf{B}'_{j,i} \neq 0 \quad \iff \quad i \leadsto j \in \mathcal{G}.
\end{equation*}

\begin{assumption}
\label{asm: invertibility}
    The matrices $(\mathbf{I} - \mathbf{D})$ and $(\mathbf{I} - \mathbf{A}_{l,l})$ are invertible.
    In the fully observed setting, this assumption reduces to the invertibility of $(\mathbf{I} - \mathbf{A})$.
\end{assumption}

\begin{assumption}
\label{asm: minimality of the graph}
    The causal graph $\mathcal{G}$ is minimal.
\end{assumption}

\begin{definition}[Global and generic identifiability]
\label{def: identifiability}
A parameter is globally identifiable if any two models satisfying the stated assumptions, having the same known causal graph, and inducing the same observational distribution assign the same value to that parameter. 
It is generically identifiable if this property holds outside a Lebesgue-measure-zero subset of the parameter space.

A model is globally, respectively generically, identifiable with respect to a specified set of target parameters if each parameter in that set is globally, respectively generically, identifiable.
\end{definition}

Our goal is to determine which nonzero indices of $\mathbf{A}$, or of $\mathbf{D}$ in the presence of latent variables, are identified from the observational distribution under Assumptions~1-5.
In particular, we study both global and generic identifiability, following the terminology of \citet{tramontano2024causalidentification}, assuming access to 
the distribution of $\mathbf{V}$ in the fully observed setting or $\mathbf{V}_o$ in the latent-variable setting. 

\section{The Non-Gaussian Case without Latent Variables}
\label{sec: non_latent non_gaussian case}

We first consider fully observed linear models with jointly independent, non-Gaussian exogenous noise variables.
The causal graph may contain directed cycles, but self-loops are excluded; hence, $\mathbf{A}_{i,i}=0$ for every $i\in[p]$.

Recall from \cref{eq: structural equation model} and \eqref{eq: equivalent form of structural equation model} that
\begin{equation*}
    \mathbf{V} = \mathbf{A} \mathbf{V} + \mathbf{N} = \mathbf{B} \mathbf{N},
\end{equation*}
where $\mathbf{B}=(\mathbf{I}-\mathbf{A})^{-1}$.
Since the components of $\mathbf{N}$ are jointly independent and non-Gaussian, independent component analysis 
identifies $\mathbf{B}$ up to a permutation and nonzero scaling of its columns \cite{HYVARINEN2000ica,shimizu06icalingam}.
Thus, an ICA output $\widetilde{\mathbf{B}}$ is of the form
\begin{equation*}
    \widetilde{\mathbf{B}}
    =
    \mathbf{B}\mathbf{P}_{\sigma}\mathbf{\Lambda},
\end{equation*}
where $\mathbf{P}_{\sigma}$ is a permutation matrix and $\mathbf{\Lambda}$ is an invertible diagonal scaling matrix.

In acyclic models, the graph structure resolves these permutation and scaling ambiguities, yielding identifiability of all direct causal effects. 
In the presence of directed cycles, however, distinct columns of $\mathbf{B}$ may have the same support. 
Consequently, a nontrivial permutation and rescaling of the columns of $\mathbf{B}$ may yield a different weighted adjacency matrix $\widetilde{\mathbf{A}}$ satisfying
\begin{equation*}
    \operatorname{supp}(\widetilde{\mathbf{A}})
    =
    \operatorname{supp}(\mathbf{A}).
\end{equation*}
Such an alternative matrix is compatible with both the known graph structure and the same observational distribution.
Hence, unlike in the acyclic setting, some direct causal
effects may fail to be identifiable.

The key observation is that any observationally equivalent model must arise from permuting and rescaling the columns of $\mathbf{B}$ in a way that preserves the zero pattern of $\mathbf{I}-\mathbf{A}$. 
A nontrivial permutation can preserve this pattern only among nodes that are joined by directed edges in both directions and have identical augmented parent sets.
These are therefore precisely the nodes whose incoming direct causal effects may remain ambiguous.

The following theorem provides the necessary and sufficient graphical conditions for global identifiability and characterizes the individual direct causal effects that remain identifiable when these conditions fail.

\begin{theorem}
\label{thm: identifiability of non-latent non-gaussian case}
    A fully observed non-Gaussian linear model whose causal graph may contain directed cycles is globally identifiable if and only if there do not exist distinct nodes $i$ and $j$ such that
    \begin{equation*}
        i \rightarrow j \in \mathcal{G}, \quad j \rightarrow i \in \mathcal{G},
    \end{equation*}
    and
    \begin{equation*}
        \mathrm{pa}(i) \cup \{i\} = \mathrm{pa}(j) \cup \{j\}.
    \end{equation*}
    Moreover, for every pair satisfying these conditions, each incoming direct causal effect of either node fails to be globally identifiable.
    In contrast, if a node $i$ does not belong to any such pair, then all incoming direct causal effects of $i$ are uniquely identifiable.
\end{theorem}

Here, the incoming direct causal effects of a node $i$ are the coefficients $\mathbf{A}_{i,j}$ corresponding to its parents $j \in \mathrm{pa}(i)$.
The proof of \Cref{thm: identifiability of non-latent non-gaussian case} is provided in the Supplementary Material.

Notably, the identifiable effects characterized above are globally identifiable, including at exceptional parameter values belonging to sets of Lebesgue measure zero.



Although {ICA} identifies $\mathbf{B}$ only up to a permutation and nonzero scaling of its columns, the known graph structure allows us to determine which columns of the {ICA} output correspond to each strongly connected component.
Let $\mathcal{C}_1,\ldots,\mathcal{C}_K$ be the strongly connected components of $\mathcal{G}$, ordered topologically in the condensation graph. 
Algorithm~\ref{alg: scc-columns} recursively identifies their corresponding column sets.

\begin{algorithm}[t]
\caption{Identifying the columns associated with strongly
connected components}
\label{alg: scc-columns}
\begin{algorithmic}[1]
\REQUIRE ICA output
$\widetilde{\mathbf{B}}\in\mathbb{R}^{p\times p}$ and
strongly connected components
$\mathcal{C}_1,\ldots,\mathcal{C}_K$ in a topological
ordering of the condensation graph
\ENSURE Column sets
$\mathcal{J}_1,\ldots,\mathcal{J}_K$ corresponding to
$\mathcal{C}_1,\ldots,\mathcal{C}_K$
\STATE $\mathcal{J}\leftarrow[p]$
\FOR{$k=1,\ldots,K$}
    \STATE Choose any $i_k\in\mathcal{C}_k$
    \STATE
    $\mathcal{J}_k
    \leftarrow
    \{j\in\mathcal{J}:
    \widetilde{\mathbf{B}}_{i_k,j}\neq 0\}$
    \STATE
    $\mathcal{J}\leftarrow
    \mathcal{J}\setminus\mathcal{J}_k$
\ENDFOR
\RETURN $\mathcal{J}_1,\ldots,\mathcal{J}_K$
\end{algorithmic}
\end{algorithm}

To see why Algorithm~\ref{alg: scc-columns} is correct, first consider the source strongly connected component $\mathcal{C}_1$. 
As noted after \Cref{asm: faithfulness}, $\mathbf{B}_{i,j}\neq 0$ precisely when $j$ has a causal path to $i$. 
Since $\widetilde{\mathbf{B}}$ differs from $\mathbf{B}$ only by a permutation and nonzero scaling of its columns, for any $i_1\in\mathcal{C}_1$, the nonzero entries of the $i_1$-th row of $\widetilde{\mathbf{B}}$ occur precisely in the columns corresponding to the nodes in $\mathcal{C}_1$.
Once these columns are removed, the same argument applies recursively to $\mathcal{C}_2,\ldots,\mathcal{C}_K$ according to their topological ordering.

\section{The Non-Gaussian Case with Latent Variables}
\label{sec: latent non_gaussian case}

We now extend our analysis to linear models with jointly independent, non-Gaussian exogenous noise variables in the presence of latent variables. 
As before, the causal graph may contain directed cycles.

In this setting, the direct causal effects among the observed variables are encoded by the entries of $\mathbf{D}$. 
To characterize the support of $\mathbf{D}$ graphically, we define an auxiliary directed graph $\mathcal{G}^{*}$ on the node set $\mathcal{V}$ by
\begin{equation*}
i \rightarrow j \in \mathcal{G}^* \iff i \stackrel{\textit{latent}}{\leadsto} j \in \mathcal{G}.
\end{equation*}
For a node $i \in \mathcal{V}$, the sets of its observed parents and observed children in $\mathcal{G}^{*}$ are denoted by $\mathrm{pa}^*(i)$ and $\mathrm{ch}^*(i)$, respectively.

Recall that
\begin{equation*}
    \mathbf{D} = \mathbf{A}_{o,o} + \mathbf{A}_{o,l} (\mathbf{I} - \mathbf{A}_{l,l})^{-1} \mathbf{A}_{l,o}
\end{equation*}




\begin{assumption}[No observed parents of latent variables]
\label{asm: no-observed-parents-of-latents}
No latent variable has an observed parent, equivalently, $\mathbf A_{l,o}=\mathbf 0$.
\end{assumption}

Under this assumption, $\mathbf D=\mathbf A_{o,o}$. 
Thus, for $i,j\in\mathcal O$, the entry $\mathbf D_{j,i}$ is the coefficient of the edge $i\to j$, and it is nonzero exactly when this edge is present in $\mathcal G$ (equivalently in $\mathcal{G}^{*}$).

The presence of latent variables introduces two
additional sources of ambiguity. 
First, because only the observed variables are sampled, the mixing matrix $\mathbf{B}'$ is generally rectangular and must be recovered using overcomplete ICA. 
Under the minimality assumption, the results of \citet{Eriksson2004IdentifiabilitySA} and \citet{salehkaleybar2020ivlingam} imply that its columns are identified almost surely, up to permutation and nonzero scaling. 
We therefore study generic identifiability in this setting.

Second, the recovered ICA output contains columns corresponding to both observed and latent noise variables.
A latent column may be indistinguishable from an observed column, creating ambiguity as to which recovered columns form the observed mixing matrix $\mathbf{B}_{o}$.

The following theorem provides sufficient graphical conditions for generic identifiability in the presence of latent variables.

\begin{theorem}[Generic identifiability of the model]
\label{thm: identifiability of latent non-gaussian case}
    A non-Gaussian linear model with latent variables whose causal graph may contain directed cycles under \Cref{asm: no-observed-parents-of-latents} is generically identifiable with respect to the observed direct-effect matrix $\mathbf{D}$ if 
    all of the following conditions hold:
    \begin{enumerate}
        \item There is no pair $(j, l) \in \mathcal{O} \times \mathcal{L}$ such that 
        \begin{equation*}
            \mathrm{de}_o (j) = \mathrm{de}_o (l),
        \end{equation*}
        and for every $k \in \mathrm{pa}^*(j) \cup \{j\}$ and $i \in \mathrm{ch}^*(l) \backslash \{j\}$, we have 
        \begin{equation*}
            i \in \mathrm{ch}^*(k) \cup \{k\}.
        \end{equation*}
        
        \item There are no distinct observed nodes $i, j \in \mathcal{O}$ such that 
        \begin{equation*}
        i \rightarrow j \in \mathcal{G}^*,
        \quad
        j \rightarrow i \in \mathcal{G}^*,
        \end{equation*}
        and 
        \begin{equation*}
        \mathrm{pa}^*(i) \cup \{i\}
        = 
        \mathrm{pa}^*(j) \cup \{j\}.
        \end{equation*}

    \end{enumerate}
\end{theorem}

The two
 conditions in \Cref{thm: identifiability of latent non-gaussian case} correspond to distinct sources of ambiguity. 
Condition~1 concerns the distinction between observed and latent noise components and Condition~2 concerns permutations among observed components. 
Even when one of these conditions fails,
some individual direct causal effects may still be identifiable. 
The following theorem gives 
a sufficient criterion for an individual effect.

\begin{theorem}[Identifiability of individual direct causal effects]
\label{thm: individual identifiability of latent non-gaussian case}
    Consider a non-Gaussian linear model with latent variables whose causal graph may contain directed cycles and suppose that \Cref{asm: no-observed-parents-of-latents} holds.
    Let $i\in\mathcal O$ be an observed node that is not involved in any violation of Condition~2 of \Cref{thm: identifiability of latent non-gaussian case}.
    Then a
    direct causal effect $\mathbf{D}_{i,k}$ is generically identifiable if there is no pair $(j,l)\in\mathcal O\times\mathcal L$ violating Condition~1 of \Cref{thm: identifiability of latent non-gaussian case} such that $\{i,k\}\cap\bigl(\mathrm{pa}^*(j)\cup\{j\}\bigr) \neq\varnothing$ and $i\in\mathrm{ch}^*(l)\backslash \{j\}$.
\end{theorem}

\begin{figure}[t]
    \centering

    \begin{minipage}[b]{0.45\columnwidth}
        \centering
        \begin{tikzpicture}[
            node distance=8mm,
            obs/.style={circle,draw,fill=black,inner sep=1.8pt},
            lat/.style={circle,draw,fill=white,inner sep=1.8pt},
            >={Stealth[length=1.5mm]}
        ]
            \node[lat,label=above:$l$] (l) {};
            \node[obs,below left=of l,label=below:$j$] (j) {};
            \node[obs,below right=of l,label=below:$i$] (i) {};
            \node[obs,below right=of j,label=below:$k$] (k) {};

            \draw[->] (l) -- (j);
            \draw[->] (l) -- (i);
            \draw[->] (j) -- (i);
            \draw[->] (k) -- (j);
            \draw[->] (k) -- (i);
        \end{tikzpicture}

        {\small (a) Condition~1}
    \end{minipage}
    \hfill
    \begin{minipage}[b]{0.45\columnwidth}
        \centering
        \begin{tikzpicture}[
            node distance=8mm,
            obs/.style={circle,draw,fill=black,inner sep=1.8pt},
            >={Stealth[length=1.5mm]}
        ]
            \node[obs,label=above:$k$] (k) {};
            \node[obs,below left=of l,label=below:$j$] (j) {};
            \node[obs,below right=of l,label=below:$i$] (i) {};
        
            \draw[->] (k) -- (i);
            \draw[->] (k) -- (j);
        
            \draw[->,bend left=22] (i) to (j);
            \draw[->,bend left=22] (j) to (i);
        \end{tikzpicture}

        {\small (b) Condition~2}
    \end{minipage}



    \caption{Examples of violations of the two conditions in
    \Cref{thm: identifiability of latent non-gaussian case}. 
    Filled nodes represent observed variables, whereas unfilled nodes represent latent variables.}
    \label{fig:latent-obstructions}
\end{figure}
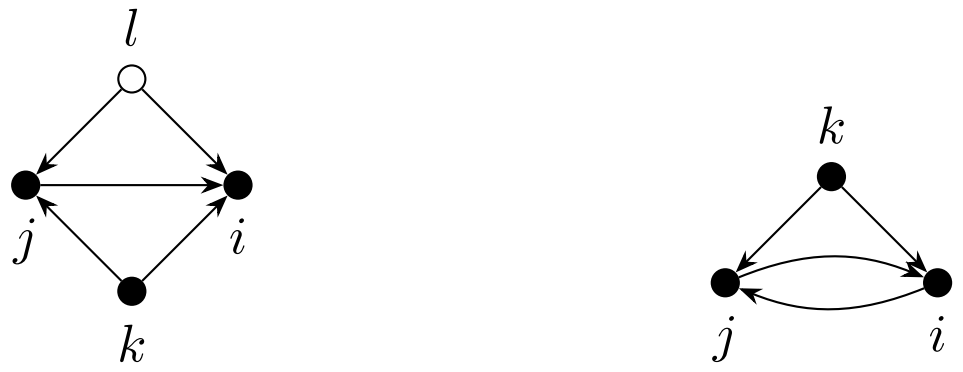

The two conditions correspond to distinct sources of non-identifiability, illustrated in \Cref{fig:latent-obstructions}.
In \Cref{fig:latent-obstructions}(a), the observed node $j$ and latent node $l$ have indistinguishable ICA columns; and in \Cref{fig:latent-obstructions}(b), the observed nodes $i$ and $j$ admit a nontrivial permutation.

The proofs of \Cref{thm: identifiability of latent non-gaussian case,thm: individual identifiability of latent non-gaussian case} are provided in the Supplementary Material.
The proof separates the identifiability problem into two parts. 
First, Condition~1 ensures that the columns of the ICA output associated with observed noise variables can be distinguished from those associated with latent noise variables.
Conditions~2 characterizes the remaining ambiguities, even when this distinction is incomplete: Condition~2 rules out nontrivial permutations among observed nodes, similar to the fully observed setting and as illustrated in \Cref{fig:latent-obstructions}(b).

\section{The Gaussian Case}
\label{sec: gaussian case}

Finally, we turn to the identifiability of direct causal effects
in linear Gaussian models with directed cycles. 
We assume that the exogenous noise vector satisfies
\begin{equation*}
    \mathbf{N}\sim\mathcal{N}
    (\mathbf{0},\mathbf{\Omega}),
\end{equation*}
where $\mathbf{\Omega}$ is diagonal with strictly positive
diagonal entries. 
Thus, the components of $\mathbf{N}$ are jointly independent and have nonzero variances.
Unlike in the non-Gaussian setting, independent component analysis cannot distinguish the individual noise components.
Consequently, the observational distribution contains only second-order information.

Since
$
    \mathbf{V}
    =
    (\mathbf{I}-\mathbf{A})^{-1}\mathbf{N},
$
we have
\begin{equation*}
    \mathbf{V}
    \sim
    \mathcal{N}(\mathbf{0},\boldsymbol{\Sigma}),
\end{equation*}
where
$
    \boldsymbol{\Sigma}
    =
    (\mathbf{I}-\mathbf{A})^{-1}
    \boldsymbol{\Omega}
    (\mathbf{I}-\mathbf{A})^{-\top}.
$
Equivalently, the precision matrix satisfies
\begin{equation*}
    \boldsymbol{\Theta}
    :=
    \boldsymbol{\Sigma}^{-1}
    =
    (\mathbf{I}-\mathbf{A})^{\top}
    \boldsymbol{\Omega}^{-1}
    (\mathbf{I}-\mathbf{A}).
\end{equation*}

Thus, even with infinitely many observational samples, the identification problem reduces to determining whether $\mathbf{A}$ is uniquely determined from $\boldsymbol{\Theta}$, subject to the known graph structure and an unknown diagonal noise covariance matrix.

We 
study the simplest cyclic setting: a fully observed graph consisting of a single directed cycle. 
Despite the simplicity of this graph, the edge weights are generically not identifiable. 
In fact, except on a measure-zero set of weighted adjacency matrices $\mathbf{A}$, infinitely many distinct matrices $\mathbf{A}'$ with the same support can produce the same observational distribution as $\mathbf{A}$ under suitable choices of the noise covariances of both models.

\begin{theorem}
\label{thm: non-identifiability of gaussian case}
    Consider a fully observed linear Gaussian model whose causal graph consists of a single directed cycle.
    No direct causal effect is identifiable unless 
    \begin{equation*}
        p > 2 \quad \text{and} \quad \prod_{i,j: \mathbf{A}_{i,j} \neq 0} \vert \mathbf{A}_{i,j} \vert = 1.
    \end{equation*}
    The latter condition holds only on a set of Lebesgue measure zero.
\end{theorem}
The proof of \Cref{thm: non-identifiability of gaussian case} is provided in the Supplementary Material.
We next provide a proof sketch by equating the precision matrices of two models with the same cycle structure.
In the characterization below, we fix $\mathbf{A}$ and seek all $\mathbf{A}'$ for which such equality holds for some positive diagonal matrices $\boldsymbol{\Omega}$ and $\boldsymbol{\Omega}'$. 
These noise covariances, and hence the common precision matrix, may depend on $\mathbf{A}'$.
Write 
\begin{equation*}
    \boldsymbol{\Omega}^{-1}
    =
    \operatorname{diag}(\gamma_1,\ldots,\gamma_p)
    ,\quad
    (\boldsymbol{\Omega}')^{-1}
    =
    \operatorname{diag}(\gamma_1',\ldots,\gamma_p').
\end{equation*}

Without loss of generality, label the nodes according to their order along the cycle, so that the nonzero entries of $\mathbf{A}$ are
\begin{equation*}
    \mathbf{A}_{1,2},\ldots,
    \mathbf{A}_{p-1,p},\mathbf{A}_{p,1}.
\end{equation*}
Using cyclic indexing, write $\mathbf{A}_{p,p+1}:=\mathbf{A}_{p,1}$.

For $p>2$, equality of the diagonal and off-diagonal entries
of the two precision matrices yields, respectively,
\begin{equation*}
    \gamma_i
    +
    \gamma_{i-1}\mathbf{A}_{i-1,i}^{2}
    =
    \gamma_i'
    +
    \gamma_{i-1}'
    (\mathbf{A}_{i-1,i}')^{2},
\end{equation*}
and
\begin{equation*}
    \gamma_i\mathbf{A}_{i,i+1}
    =
    \gamma_i'
    \mathbf{A}_{i,i+1}',
    \qquad i\in[p],
\end{equation*}
where the indices are interpreted cyclically. 
The off-diagonal equations express each alternative noise precision $\gamma_i'$ in terms of the corresponding edge weight $\mathbf{A}_{i,i+1}'$. 
Substituting these expressions into the diagonal equations gives a recursion relating consecutive edge weights:
\begin{equation*}
    \gamma_i
    \frac{
        \mathbf{A}_{i,i+1}'-\mathbf{A}_{i,i+1}
    }{
        \mathbf{A}_{i,i+1}'
    }
    =
    \gamma_{i-1}\mathbf{A}_{i-1,i}
    \bigl(
        \mathbf{A}_{i-1,i}'-\mathbf{A}_{i-1,i}
    \bigr).
\end{equation*}
If any edge weight agrees between $\mathbf{A}$ and $\mathbf{A}'$, the recursion implies $\mathbf{A}'=\mathbf{A}$. 
Otherwise, multiplying these relations around the cycle and canceling the nonzero differences eliminates the noise precisions and yields
\begin{equation*}
    \prod_{i=1}^{p}
    \mathbf{A}_{i,i+1}
    \mathbf{A}_{i,i+1}'
    =1.
\end{equation*}

Positivity of the noise precisions further requires that the corresponding edge weights have the same signs and that their absolute values either all increase or all decrease. 
Conversely, these requirements together with the product constraint allow positive noise precisions to be constructed recursively: the sign restrictions ensure positivity, and the product constraint ensures consistency around the cycle.

Together with the original matrix $\mathbf{A}$, the following display therefore characterizes all matrices $\mathbf{A}'$ with the same support that can produce the same observational distribution as $\mathbf{A}$ for suitable noise covariances:
\begin{equation*}
\begin{cases}
\begin{aligned}
&\text{If } \prod_i \lvert \mathbf{A}_{i,i+1}\rvert > 1: \\[-1mm]
&\quad \mathbf{A}'_{i,i+1}
= \operatorname{sign}(\mathbf{A}_{i,i+1})x_i,
\qquad \forall i\in\{1,\ldots,p\},\\
&\quad \text{s.t.}\quad
\prod_i x_i\lvert \mathbf{A}_{i,i+1}\rvert = 1,\\
&\qquad\qquad
0<x_i<\lvert \mathbf{A}_{i,i+1}\rvert,
\qquad \forall i;
\end{aligned}
\\[2mm]
\begin{aligned}
&\text{If } \prod_i \lvert \mathbf{A}_{i,i+1}\rvert < 1: \\[-1mm]
&\quad \mathbf{A}'_{i,i+1}
= \operatorname{sign}(\mathbf{A}_{i,i+1})x_i,
\qquad \forall i\in\{1,\ldots,p\},\\
&\quad \text{s.t.}\quad
\prod_i x_i\lvert \mathbf{A}_{i,i+1}\rvert = 1,\\
&\qquad\qquad
\lvert \mathbf{A}_{i,i+1}\rvert<x_i,
\qquad \forall i;
\end{aligned}
\\[2mm]
\begin{aligned}
&\text{If } \prod_i \lvert \mathbf{A}_{i,i+1}\rvert = 1: \\[-1mm]
&\quad \mathbf{A}'_{i,i+1}
= \mathbf{A}_{i,i+1},
\qquad \forall i\in\{1,\ldots,p\}.
\end{aligned}
\end{cases}
\end{equation*} 
Thus, whenever
\begin{equation*}
    \prod_{i=1}^{p}
    \left|\mathbf{A}_{i,i+1}\right|
    \neq 1,
\end{equation*}
there are infinitely many distinct alternative edge-weight assignments, each of which can be matched with $\mathbf{A}$ under suitable noise covariances.
The common observational distribution may vary across these alternatives.
In contrast, the equality case yields only $\mathbf{A}'=\mathbf{A}$ for $p>2$ and occurs on a set of Lebesgue measure zero.


The case $p=2$ behaves differently because both directed edges contribute jointly to the same off-diagonal entry of the precision matrix. 
A separate calculation shows that, for every choice of the two edge weights, the corresponding observational equivalence class is infinite. 
Hence, no direct causal effect is identifiable when $p=2$.

This failure is a consequence of feedback rather than Gaussianity alone. 
When the graph is acyclic and fully observed, its topological ordering allows the noise variances and the rows of $\mathbf{A}$ to be recovered recursively from the precision matrix. 
This also follows from the characterization of distribution equivalence for acyclic directed graphs in \citet{ghassami2020characterizing}.
This standard fact provides a useful comparison with the cyclic setting.

We also discuss the corresponding results when all candidate models are required to be stable in the Supplementary Material.


\begin{remark}[Relation to \citet{drton2011identifiability}]
For a fixed directed cycle on $p > 2$ nodes, Lemma~9 of \citet{drton2011identifiability} establishes that a fixed observational precision matrix admits at most two parameter pairs, and generically exactly two. 
Our characterization instead fixes the weighted adjacency matrix $\mathbf{A}$ and describes all matrices $\mathbf{A}'$ with the same support for which there exist positive diagonal noise covariance matrices $\boldsymbol{\Omega}$ and $\boldsymbol{\Omega}'$ satisfying
\[
(\mathbf{I}-\mathbf{A})^\top
\boldsymbol{\Omega}^{-1}(\mathbf{I}-\mathbf{A})
=
(\mathbf{I}-\mathbf{A}')^\top
(\boldsymbol{\Omega}')^{-1}(\mathbf{I}-\mathbf{A}').
\]
Both noise covariance matrices may depend on $\mathbf{A}'$; hence, the common precision matrix may vary across these comparisons. 
The existence of infinitely many such alternatives is therefore consistent with having at most two parameter pairs for each fixed precision matrix.
\end{remark}

\section{Conclusion}
\label{sec: conclusion}
We studied the identifiability of direct causal effects in linear structural causal models with directed cycles. 
In the fully observed non-Gaussian setting, we provided necessary and sufficient graphical conditions for global identifiability and characterized the effects that remain identifiable otherwise. 
We extended these results to models with latent variables and derived graphical conditions for generic identifiability. 
In the Gaussian setting, we showed that even a single directed cycle generically admits infinitely many observationally equivalent edge-weight assignments. 
These results demonstrate that feedback cycles introduce fundamental identifiability obstructions that are absent in acyclic models.
Important directions for future work include developing practical estimation procedures based on these identifiability results and extending the analysis beyond linear structural models.

\section{Acknowledgments}
This work was partially supported by the SNSF project 200021 204355, \emph{Causal Reasoning Beyond Markov Equivalencies}.

\bibliography{ref}



\newpage
\onecolumn
\appendix

\makeatletter
\begin{center}
    {\LARGE\bfseries Supplementary Material\par}
    \vspace{0.4em}
    {\LARGE\bfseries
    Causal Effect Identifiability in Linear Structural Causal Models with Cycles\par}
    \vspace{1.5em}
\end{center}
\makeatother

These appendices are organized as follows:
\begin{itemize}
    \item Appendix~\ref{app: ica background} reviews independent component analysis (ICA) in the fully observed and latent-variable settings.
    \item Appendix~\ref{app: proof non-latent non-gaussian case} proves \Cref{thm: identifiability of non-latent non-gaussian case} for fully observed non-Gaussian models.
    \item Appendix~\ref{app: proof latent non-gaussian case} proves \Cref{thm: identifiability of latent non-gaussian case,thm: individual identifiability of latent non-gaussian case} for non-Gaussian models with latent variables.
    \item Appendix~\ref{app: proof gaussian case} proves \Cref{thm: non-identifiability of gaussian case} for fully observed Gaussian models on a single directed cycle.
    \item Appendix~\ref{app:worked-examples} illustrates the graphical conditions in Theorems~\ref{thm: identifiability of non-latent non-gaussian case}--\ref{thm: individual identifiability of latent non-gaussian case} through worked examples.
    \item Appendix~\ref{app:gaussian-stability} examines how strict stability affects identifiability in Gaussian models on a single directed cycle, distinguishing two-node cycles from cycles of length at least three.
\end{itemize}


\section{ICA Background}
\label{app: ica background}
Independent component analysis (ICA) studies linear mixtures of independent sources. 
In the fully observed model, the sources are the exogenous noises, and the observed vector can be written as
\[
    \mathbf V = \sum_{j=1}^{p}\mathbf B_{:,j}N_j,
    \qquad \mathbf B=(\mathbf I-\mathbf A)^{-1}.
\]
Permuting the terms in the sum, or multiplying $\mathbf B_{:,j}$ by a nonzero constant and dividing $N_j$ by that constant, gives the same observed vector. 
Since $\mathbf B$ is invertible and the noises are independent and non-Gaussian, these are the only ambiguities in the mixing matrix. 
Thus any compatible mixing matrix has the form $\widetilde{\mathbf B}=\mathbf B\mathbf P_\sigma\boldsymbol\Lambda$, where $\mathbf P_\sigma$ is a permutation matrix and $\boldsymbol\Lambda$ is an invertible diagonal matrix. 
The known graph restricts the column orderings through the zero pattern of $\mathbf B^{-1}=\mathbf I-\mathbf A$.
For each admissible ordering, the unit diagonal of $\mathbf I-\mathbf A$ fixes the column scales.

With latent variables, the observed vector satisfies $\mathbf V_o=\mathbf B_o\mathbf N_o+\mathbf B_l\mathbf N_l$.
The mixing matrix $\mathbf B'=[\mathbf B_o\;\mathbf B_l]$ has more columns than rows, giving an \emph{overcomplete} ICA model. 
To see the role of minimality, write $\mathbf b_j=\mathbf B'_{:,j}$. 
If $\mathbf b_i=0$, setting $N_i$ to zero preserves $\mathbf V_o$. 
If $\mathbf b_i=\alpha\mathbf b_j$ for $i\ne j$, the two noises contribute
\[
   \mathbf b_i N_i+\mathbf b_j N_j
       =\mathbf b_j(N_j+\alpha N_i),
\]
so $V_i$ is absorbable into $V_j$. 
Minimality excludes both cases.
For independent non-Gaussian noises, overcomplete ICA then identifies the unordered set of column directions of $\mathbf B'$ \citep[Proposition~3]{salehkaleybar2020ivlingam}.

Two distinct directions can have the same support, as do $(1,1)^{\top}$ and $(1,2)^{\top}$. 
The known graph constrains which recovered columns can be assigned to the observed noises to form $\mathbf B_o$. 
Under \Cref{asm: no-observed-parents-of-latents}, each admissible choice of $\mathbf B_o$ is normalized by the unit diagonal of $\mathbf B_o^{-1}=\mathbf I-\mathbf D$.
\Cref{thm: identifiability of latent non-gaussian case} gives sufficient graphical conditions for all such choices to yield the same $\mathbf D$ for generic edge coefficients. 
\Cref{thm: individual identifiability of latent non-gaussian case} gives a corresponding criterion for a single entry $\mathbf D_{i,k}$.

 \section{Proof of the Non-Gaussian Case without Latent Variables}
 \label{app: proof non-latent non-gaussian case}

\begin{proof}[Proof of \Cref{thm: identifiability of non-latent non-gaussian case}]
Recall that $\mathbf{B} = (\mathbf{I} - \mathbf{A})^{-1}$ and $\mathbf{V} = \mathbf{B} \mathbf{N}$.
Since independent component analysis \cite{HYVARINEN2000ica} identifies $\mathbf{B}$ up to a permutation and nonzero scaling of its columns, the identification problem reduces to determining when the graph structure uniquely resolves these ambiguities.
More precisely, given an {ICA} output $\widetilde{\mathbf{B}}$ and the known support of $\mathbf{A}$, we seek conditions under which each entry of $\mathbf{A}$ is uniquely determined.

Suppose that another weighted adjacency matrix $\mathbf{A}'$ has the same support as $\mathbf{A}$ ($\mathbf{A}_{i,j} \neq 0$ if and only if $\mathbf{A}'_{i,j} \neq 0$) and yields the same {ICA} output $\widetilde{\mathbf{B}}$.
Then there exist permutation matrices $\mathbf{P}_1, \mathbf{P}_2$ and invertible diagonal scaling matrices $\mathbf{\Lambda}_1, \mathbf{\Lambda}_2$ such that
\begin{equation*}
    \widetilde{\mathbf{B}} 
    = 
    (\mathbf{I} - \mathbf{A})^{-1} \mathbf{P}_1 \mathbf{\Lambda}_1
    =
    (\mathbf{I} - \mathbf{A}')^{-1} \mathbf{P}_2 \mathbf{\Lambda}_2,
\end{equation*}
Rearranging gives
\begin{equation*}
    (\mathbf{I} - \mathbf{A})^{-1} \mathbf{P}_1 \mathbf{\Lambda}_1 \mathbf{\Lambda}^{-1}_2 \mathbf{P}^{-1}_2
    =
    (\mathbf{I} - \mathbf{A}')^{-1},
\end{equation*}
and hence
\begin{equation*}
    \mathbf{P}_2 \mathbf{\Lambda}_2 \mathbf{\Lambda}^{-1}_1 \mathbf{P}^{-1}_1 (\mathbf{I} - \mathbf{A})
    =
    \mathbf{I} - \mathbf{A}'.
\end{equation*}

Since the product of permutation and diagonal scaling matrices can again be written as a diagonal scaling followed by a permutation, there exist a permutation matrix $\mathbf{P}$ and an invertible diagonal matrix $\mathbf{\Lambda} = \mathrm{diag}(\gamma_1, \cdots, \gamma_p)$ such that
\begin{equation}
\label{eq: non-latent non-gaussian equality constraint in matrix form}
    \mathbf{\Lambda} \mathbf{P} (\mathbf{I} - \mathbf{A}) = \mathbf{I} - \mathbf{A}'.
\end{equation}

Writing \cref{eq: non-latent non-gaussian equality constraint in matrix form} entrywise, we obtain
\begin{equation*}
    \gamma_i \sum_{k} \mathbf{P}_{i,k} (\mathbf{I}_{k,j} - \mathbf{A}_{k,j}) = \mathbf{I}_{i,j} - \mathbf{A}'_{i,j},
    \quad \forall i,j.
\end{equation*}

Each row and column of a permutation matrix contains exactly one nonzero entry, equal to 1.
We may therefore view $\mathbf{P}$ as the adjacency matrix of a directed graph $\mathcal{G}_{\mathbf{P}}$ whose connected components are disjoint directed cycles, including cycles of length one.
Let $i_1, \cdots, i_h$ be the nodes of one such cycle, where $1 \leq h \leq p$, so that $\mathbf{P}_{i_k, i_{k+1}} = 1$ for every $k \in \{1, \cdots, h\}$ with cyclic indexing $i_{h+1} = i_1$.
For a fixed $k$, \cref{eq: non-latent non-gaussian equality constraint in matrix form} then gives
\begin{equation*}
\gamma_{i_k} (\mathbf{P}_{i_k, j} - \mathbf{A}_{i_{k+1}, j}) = \mathbf{I}_{i_k, j} - \mathbf{A}'_{i_k, j}, \quad \forall j.
\end{equation*}

Therefore, we obtain the following cases:
\begin{itemize}
    \item If $j \neq i_k, i_{k+1}$, then $\gamma_{i_k} \mathbf{A}_{i_{k+1}, j} = \mathbf{A}'_{i_k, j}$.
    \item If $j = i_k \neq i_{k+1}$, then $-\gamma_{i_k} \mathbf{A}_{i_{k+1}, i_k} = 1$.
    \item If  $j = i_{k+1} \neq i_k$, then $\gamma_{i_k} = - \mathbf{A}'_{i_k, i_{k+1}}$.
    \item If $j = i_k = i_{k+1}$, then $\gamma_j = 1$.
\end{itemize}
The last case corresponds to a cycle of length one in $\mathcal{G}_{\mathbf{P}}$.

As a direct consequence of the case-wise relations above, if $i_k \neq i_{k+1}$, then
\begin{equation}
\label{eq: neighbors connected for loop in P}
\mathbf{A}_{i_{k+1}, i_k} \neq 0 \quad \text{and} \quad \mathbf{A}_{i_k, i_{k+1}} \neq 0.
\end{equation}
Moreover, for every $j \neq i_k, i_{k+1}$,
\begin{equation}
\label{eq: same row structure for loop of P}
    \mathbf{A}_{i_k, j} \neq 0 \iff \mathbf{A}_{i_{k+1}, j} \neq 0.
\end{equation}

\begin{lemma}
\label{lem: same row structure for loop of P}
    For every $k \neq l \in \{1, \cdots, h\}$,
    \begin{equation*}
    \mathbf{A}_{i_k, i_l} \neq 0.
    \end{equation*}
\end{lemma}
\begin{proof}
    We proceed by induction on the distance between $i_k$ and $i_l$ along the cycle in $\mathcal{G}_{\mathbf{P}}$.
    
    The claim holds for adjacent nodes by \cref{eq: neighbors connected for loop in P}.
    Now assume that, for some  $t < h$, the claim holds whenever the cyclic distance between $i_k$ and $i_l$ is at most $t$.
    In particular, $\mathbf{A}_{i_{l+t}, i_{l}} \neq 0$ for every $l \in \{1, \cdots, h\}$.

    Applying \cref{eq: same row structure for loop of P} to the consecutive nodes $i_{l+t}$ and $i_{l+t+1}$, we obtain $\mathbf{A}_{i_{l+t+1}, i_{l}} \neq 0$.
    Thus, the claim also holds for cyclic distance $t+1$, completing the induction.
\end{proof}

By \Cref{lem: same row structure for loop of P}, every cycle of $\mathcal{G}_{\mathbf{P}}$ corresponds to a directed clique of the same size in $\mathcal{G}$.
Moreover, a similar induction argument shows that if a node $j$ is a parent of one node $i_k$ in the cycle, then $j$ is a parent of every node $i_l$ in that cycle.
Hence, for all $k,l \in \{1, \cdots, h\}$, $\mathrm{pa}(i_k) \cup \{i_k\} = \mathrm{pa}(i_l) \cup \{i_l\}$.
On the other hand, if $i$ is a fixed point of the permutation, equivalently $\mathbf{P}_{i,i} = 1$, then the fourth case above gives $\gamma_i = 1$.

Therefore, if there is no node $j \neq i$ such that $i \rightarrow j, j \rightarrow i \in \mathcal{G}$ and $\mathrm{pa}(i) \cup \{i\} = \mathrm{pa}(j) \cup \{j\}$, then $i$ cannot belong to a nontrivial cycle of $\mathcal{G}_{\mathbf{P}}$.
Hence, $i$ must be a fixed point of the permutation, so that $\gamma_i = 1$ and $\mathbf{P}_{i,i} = 1$.
It then follows from \cref{eq: non-latent non-gaussian equality constraint in matrix form} that
\begin{equation*}
    \mathbf{A}'_{i, k} = \mathbf{A}_{i, k} \quad \forall k.
\end{equation*}
Thus, all incoming direct causal effects of node $i$ are uniquely identifiable.

It remains to prove the converse direction.
Suppose there exist distinct nodes $i$ and $j$ such that $i \rightarrow j, j \rightarrow i \in \mathcal{G}$ and $\mathrm{pa}(i) \cup \{i\} = \mathrm{pa}(j) \cup \{j\}$.
We construct a matrix $\mathbf{A}' \neq \mathbf{A}$ with the same support as $\mathbf{A}$, which differs from $\mathbf A$ only in its $i$-th and $j$-th rows and yields the same ICA output $\widetilde{\mathbf{B}}$.

In \cref{eq: non-latent non-gaussian equality constraint in matrix form}, choose $\mathbf{P}$ to swap $i$ and $j$ while fixing every other node:
\begin{equation*}
\mathbf{P}_{i,j} = \mathbf{P}_{j,i} = 1, \qquad \mathbf{P}_{k,k} = 1 \quad \forall k \notin \{i, j\}.
\end{equation*}

Set $\gamma_i = \frac{-1}{\mathbf{A}_{j,i}}$, $\gamma_j = \frac{-1}{\mathbf{A}_{i,j}}$, and $\gamma_k = 1$ for all $k \notin \{i, j\}$.

Then $\mathbf{A}'$ differs from $\mathbf{A}$ only in rows $i$ and $j$, and is given by
\begin{equation*}
    \begin{cases}
        \mathbf{A}'_{i,k} = -\frac{\mathbf{A}_{j,k}}{\mathbf{A}_{j,i}}, \quad \forall k \neq i,j,
        \\
        \mathbf{A}'_{j,k} = -\frac{\mathbf{A}_{i,k}}{\mathbf{A}_{i,j}}, \quad \forall k \neq i,j,
        \\
        \mathbf{A}'_{i,j} = \frac{1}{\mathbf{A}_{j,i}},
        \\
        \mathbf{A}'_{j,i} = \frac{1}{\mathbf{A}_{i,j}},
        \\
        \mathbf{A}'_{k,k} = 0, \quad \forall k,
        \\
        \mathbf{A}'_{k,l} = \mathbf{A}_{k,l}, \quad \forall k \notin \{i,j\},\ \forall l.
    \end{cases}
\end{equation*}
By construction, $\mathbf{A}'$ satisfies \cref{eq: non-latent non-gaussian equality constraint in matrix form}, and therefore yields the same {ICA} output as $\mathbf{A}$.

To complete the proof, it remains to show that $\mathbf{A}' \neq \mathbf{A}$.
This holds whenever at least one of the following conditions is satisfied:
\begin{equation*}
    \mathbf{A}_{i,j} \mathbf{A}_{j,i} \neq 1,
\end{equation*}
or there exists $k \notin \{i,j\}$ such that 
\begin{equation*}
    \mathbf{A}_{i,k} \mathbf{A}_{j,i} \neq - \mathbf{A}_{j,k}.
\end{equation*}

Suppose, to the contrary, that neither condition holds.
Then $\mathbf{A}_{i,j} \mathbf{A}_{j,i} =1$ and $\mathbf{A}_{i,k} \mathbf{A}_{j,i} = - \mathbf{A}_{j,k}$ for every $k \notin \{i, j\}$.

Consequently, for every $k \in \{1,\cdots, p\}$,
\begin{equation}
\label{eq: linear dependent rows: non-latent non-gaussian}
    [\mathbf{I} - \mathbf{A}]_{j,k} = -\mathbf{A}_{j,i} [\mathbf{I} - \mathbf{A}]_{i,k}.
\end{equation}

Thus, the $i$-th and the $j$-th rows of $(\mathbf{I} - \mathbf{A})$ are linearly dependent. 
This contradicts the  invertibility of  $(\mathbf{I} - \mathbf{A})$.
Therefore, $\mathbf{A} \neq \mathbf{A}'$.

To show that each incoming direct causal effect of either $i$ or $j$ fails to be globally identifiable, choose $\mathbf A$ by assigning the same weight $\varepsilon>0$ to every edge of $\mathcal G$.
Take $\varepsilon<1$ sufficiently small that every row sum of $\mathbf A$ is less than one. 
Then $\mathbf I-\mathbf A$ is invertible and
\[
    \mathbf B=(\mathbf I-\mathbf A)^{-1}
        =\sum_{m=0}^{\infty}\mathbf A^m.
\]
Since all edge weights are positive, $\mathbf B_{u,v}>0$ exactly when $u$ is reachable from $v$, including the path of length zero.
Thus \Cref{asm: faithfulness} holds.

Apply the transposition of $i$ and $j$ constructed above. 
The swap formulas give
\[
    \mathbf A'_{i,j}=\mathbf A'_{j,i}=\frac{1}{\varepsilon}.
\]
Moreover, every parent $k\notin\{i,j\}$ of either node is a parent of both, since $i$ and $j$ have the same augmented parent set. 
For each such $k$, the same formulas give
\[
    \mathbf A'_{i,k}=\mathbf A'_{j,k}=-1.
\]
Hence every incoming coefficient of $i$ or $j$ differs from its original value $\varepsilon$.

It remains to verify that the two models are observationally equivalent and satisfy the stated assumptions. 
By construction, $\mathbf A'$ has the same support as $\mathbf A$, and
\[
    \mathbf I-\mathbf A'
    =\boldsymbol\Lambda\mathbf P(\mathbf I-\mathbf A)
\]
is invertible. 
Taking $\mathbf N'=\boldsymbol\Lambda\mathbf P\mathbf N$ preserves independence and non-Gaussianity and gives $(\mathbf I-\mathbf A')\mathbf V=\mathbf N'$, so the two models induce the same observational distribution. 
The mixing matrix of the second model is $\mathbf B'=\mathbf B\mathbf P^{-1}\boldsymbol\Lambda^{-1}$.
The nodes $i$ and $j$ are mutually reachable and therefore have the same descendants.
Their columns in $\mathbf B$ have the same support, so interchanging and rescaling these columns preserves \Cref{asm: faithfulness}. 
Thus the two admissible models differ in every incoming coefficient of $i$ and $j$, proving that each such
coefficient fails to be globally identifiable.
This completes the proof of \Cref{thm: identifiability of non-latent non-gaussian case}.
\end{proof}

\section{Proof of the Non-Gaussian Case with Latent Variables}
\label{app: proof latent non-gaussian case}

\begin{proof}[Proof of \Cref{thm: identifiability of latent non-gaussian case,thm: individual identifiability of latent non-gaussian case}]

As discussed earlier, under \Cref{asm: minimality of the graph}, overcomplete ICA identifies \(\mathbf{B}'\) almost surely, up to a permutation and nonzero scaling of its columns.
We first determine which assignments of these columns to observed variables are compatible with the known graph.
Under Conditions~1 and~2, these restrictions determine the entire matrix \(\mathbf{D}\). 
To prove \Cref{thm: individual identifiability of latent non-gaussian case}, we fix an observed edge \(k\to i\) satisfying the stated graphical conditions.
We show that, for generic parameters, every model with the same graph and observational distribution assigns the same value to the direct effect \(\mathbf{D}_{i,k}\).

For each observed node \(i\), let \(S_i:=\mathrm{pa}^*(i)\cup\{i\}\) denote its augmented set of observed parents.
Under \(\mathbf{A}_{l,o}=\mathbf{0}\), we have
\[
    \mathbf{D}=\mathbf{A}_{o,o}, \qquad
    \mathbf{R}:=\mathbf{I}-\mathbf{D}, \qquad
    \mathbf{C}:=\mathbf{A}_{o,l}(\mathbf{I}-\mathbf{A}_{l,l})^{-1}.
\]
Thus \(\mathbf{B}_o=\mathbf{R}^{-1}\) and \(\mathbf{B}'=\mathbf{B}_o[\,\mathbf{I}\ \mathbf{C}\,]\).
Since the graph has no self-loops, \(\mathbf{R}_{i,i}=1\), and the support of row \(i\) of \(\mathbf{R}\) is \(S_i\).

Consider another model on the same graph that satisfies the stated assumptions and induces the same distribution of \(\mathbf{V}_o\).
We use a tilde to denote its matrices.
By the ICA result, for generic parameters, we have
\[
    \widetilde{\mathbf{B}}'=\mathbf{B}'\mathbf{P}\boldsymbol{\Sigma}
\]
for a permutation matrix \(\mathbf{P}\) and an invertible diagonal matrix \(\boldsymbol{\Sigma}\).
Write \(\mathbf{P}\mathbf{e}_j=\mathbf{e}_{\sigma(j)}\), so that the alternative model assigns the original column \(\sigma(j)\) to node \(j\).
Restricting this equality to the columns indexed by \(\mathcal{O}\) gives
\[
    \widetilde{\mathbf{B}}_o=\mathbf{B}_o\mathbf{M}\boldsymbol{\Sigma}_o,
    \qquad
    \mathbf{M}:=\mathbf{P}_{o,o}+\mathbf{C}\mathbf{P}_{l,o},
    \qquad
    \boldsymbol{\Sigma}_o:=\boldsymbol{\Sigma}_{o,o}
         =\operatorname{diag}(\gamma_j)_{j\in\mathcal{O}}.
\]
In particular, column \(j\) of \(\mathbf{M}\) is \(\mathbf{e}_t\) if \(\sigma(j)=t\in\mathcal{O}\), and is \(\mathbf{C}_{:,\ell}\) if \(\sigma(j)=\ell\in\mathcal{L}\).
Both observed mixing matrices are invertible, so \(\mathbf{M}\) is invertible as well.
Let \(\mathbf{Q}:=\mathbf{M}^{-1}\) and \(\widetilde{\mathbf{R}}:=\mathbf{I}-\widetilde{\mathbf{D}}\).
We will use the two equivalent identities
\begin{equation}
    \label{eq:latent-column-row-identities}
    \boldsymbol{\Sigma}_o\widetilde{\mathbf{R}}=\mathbf{Q}\mathbf{R},
    \qquad
    \mathbf{R}=\mathbf{M}\boldsymbol{\Sigma}_o\widetilde{\mathbf{R}}.
\end{equation}

\begin{lemma}
\label{lem:latent-column-assignment}
For generic edge coefficients, every column assignment \(\sigma\) arising from an observationally equivalent model satisfies the following properties for each \(j\in\mathcal{O}\).
\begin{enumerate}
    \item[(i)] If \(\sigma(j)=t\in\mathcal{O}\), then \(S_j=S_t\).
    \item[(ii)] If \(\sigma(j)=\ell\in\mathcal{L}\), then
    \(\mathrm{de}_o(j)=\mathrm{de}_o(\ell)\) and \(S_j\subseteq S_t\) for every \(t\in\mathrm{ch}^*(\ell)\).
\end{enumerate}
\end{lemma}

\begin{proof}[Proof of \Cref{lem:latent-column-assignment}]
Fix a permutation \(\mathbf{P}\).
If \(\det\mathbf{M}\) vanishes identically, this permutation cannot arise from an alternative model.
Otherwise, the entries of \(\mathbf{Q}\) are rational functions of the free coefficients in \(\mathbf{A}_{o,l}\) and \(\mathbf{A}_{l,l}\).
In particular, they do not depend on the free coefficients in \(\mathbf{A}_{o,o}\).
Writing the first identity in \eqref{eq:latent-column-row-identities} entrywise gives
\begin{equation}
    \label{eq:latent-observed-edge-expansion}
    \gamma_i\widetilde{\mathbf{R}}_{i,k}
    =\mathbf{Q}_{i,k}
     -\sum_{t\in\mathrm{ch}^*(k)}
          \mathbf{Q}_{i,t}\mathbf{D}_{t,k},
    \qquad i,k\in\mathcal{O}.
\end{equation}
If \(k\notin S_i\), the left-hand side vanishes because the alternative model has the same graph.
On the right, the entries \(\mathbf{D}_{t,k}=(\mathbf{A}_{o,o})_{t,k}\) in the sum are distinct free parameters.
The expression therefore vanishes identically only if its constant coefficient \(\mathbf{Q}_{i,k}\) and each coefficient \(-\mathbf{Q}_{i,t}\), \(t\in\mathrm{ch}^*(k)\), vanish.
Otherwise, clearing denominators gives a nonzero polynomial whose zero set has Lebesgue measure zero.
There are only finitely many permutations and pairs \((i,k)\), so we may exclude all these exceptional sets at once.
It follows that, for every compatible assignment,
\begin{equation}
    \label{eq:latent-parent-containment}
    \mathbf{Q}_{i,t}\ne 0 \quad\Longrightarrow\quad S_t\subseteq S_i.
\end{equation}
Indeed, any \(k\in S_t\setminus S_i\) would force \(\mathbf{Q}_{i,t}=0\), either as the constant coefficient in \eqref{eq:latent-observed-edge-expansion} if \(k=t\), or as the coefficient of \(-\mathbf{D}_{t,k}\) if \(k\in\mathrm{pa}^*(t)\).

The same restriction holds for \(\mathbf{M}=\mathbf{Q}^{-1}\).
To see this, let \(\mathcal{E}\) be the set of \(p_o\times p_o\) matrices \(\mathbf{X}\) satisfying \(\mathbf{X}_{i,t}=0\) whenever \(S_t\not\subseteq S_i\).
This set contains the identity and is closed under linear combinations.
It is also closed under multiplication, since a nonzero summand \(\mathbf{X}_{i,u}\mathbf{Y}_{u,t}\) in a product of two such matrices requires \(S_t\subseteq S_u\subseteq S_i\).
By the Cayley--Hamilton theorem \citep[Theorem 9.64]{axler2024linear}, the inverse of an invertible matrix is a polynomial in that matrix.
Hence \(\mathbf{Q}\in\mathcal{E}\) implies \(\mathbf{M}\in\mathcal{E}\).

Suppose first that \(\sigma(j)=t\in\mathcal{O}\).
Then
\(\mathbf{M}\mathbf{e}_j=\mathbf{e}_t\) and \(\mathbf{Q}\mathbf{e}_t=\mathbf{e}_j\).
The nonzero entries \(\mathbf{M}_{t,j}\) and \(\mathbf{Q}_{j,t}\) give \(S_j\subseteq S_t\) and \(S_t\subseteq S_j\), respectively.
This proves~(i).

Now suppose that \(\sigma(j)=\ell\in\mathcal{L}\).
The columns \(\widetilde{\mathbf{B}}'_{:,j}\) and \(\mathbf{B}'_{:,\ell}\) are proportional.
By \Cref{asm: faithfulness}, their supports are \(\mathrm{de}_o(j)\) and \(\mathrm{de}_o(\ell)\), respectively, so these sets coincide.
Moreover, the support of \(\mathbf{C}_{:,\ell}\) is generically \(\mathrm{ch}^*(\ell)\).
Indeed, for sufficiently small latent edge weights, expanding \((\mathbf{I}-\mathbf{A}_{l,l})^{-1}\) as a Neumann series expresses \(\mathbf{C}_{t,\ell}\) as a sum over directed walks from \(\ell\) to \(t\) with latent internal nodes.
If no such path exists, this rational function vanishes on a neighborhood of the origin and hence identically.
If a path exists, choosing all edge weights small and positive makes the entry positive, so its zero set has measure zero.
Thus, for each \(t\in\mathrm{ch}^*(\ell)\), we have \(\mathbf{M}_{t,j}=\mathbf{C}_{t,\ell}\ne0\) generically.
Since \(\mathbf{M}\in\mathcal{E}\), this gives \(S_j\subseteq S_t\), proving~(ii).
\end{proof}

For observed \(h,t\), the relation \(h\in S_t\) is equivalent to \(t\in\mathrm{ch}^*(h)\cup\{h\}\).
Consequently, part~(ii) of \Cref{lem:latent-column-assignment} implies that whenever a latent column \(\ell\) is assigned to an observed node \(j\), the pair \((j,\ell)\) violates Condition~1 of \Cref{thm: identifiability of latent non-gaussian case}.

We now prove \Cref{thm: identifiability of latent non-gaussian case}.
Condition~1 excludes every assignment of a latent column to an observed node.
Hence, for every \(j\in\mathcal{O}\), we have \(\sigma(j)=t\in\mathcal{O}\) and \(S_j=S_t\) by \Cref{lem:latent-column-assignment}(i).
If \(t\ne j\), then \(j\in S_t\) and \(t\in S_j\), so \(j\to t\) and \(t\to j\) are both edges of \(\mathcal{G}^*\).
Together with \(S_j=S_t\), this contradicts Condition~2.
Thus \(\sigma(j)=j\) for every observed node, and \(\mathbf{M}=\mathbf{I}\).

Equation~\eqref{eq:latent-column-row-identities} now gives \(\mathbf{R}=\boldsymbol{\Sigma}_o\widetilde{\mathbf{R}}\).
Both matrices \(\mathbf{R}\) and \(\widetilde{\mathbf{R}}\) have unit diagonal, so \(\gamma_i=1\) for every \(i\in\mathcal{O}\).
Hence \(\widetilde{\mathbf{D}}=\mathbf{D}\), proving generic identifiability of all direct causal effects among the observed variables.

To prove \Cref{thm: individual identifiability of latent non-gaussian case}, fix an incoming edge \(k\to i\) satisfying its hypotheses.
For columns \(i\) and \(k\), row \(i\) of the second identity in \eqref{eq:latent-column-row-identities} gives
\[
    \mathbf{R}_{i,h}
       =\sum_{j\in\mathcal{O}}\mathbf{M}_{i,j}\gamma_j
             \widetilde{\mathbf{R}}_{j,h},
    \qquad h\in\{i,k\}.
\]
We show that only \(j=i\) can contribute to either sum.
Fix \(j\ne i\) with \(\mathbf{M}_{i,j}\ne0\).
If \(\sigma(j)\) is observed, column \(j\) of \(\mathbf{M}\) must be \(\mathbf{e}_i\).
In that case \Cref{lem:latent-column-assignment}(i) gives \(S_j=S_i\).
As above, the distinct nodes \(i,j\) would then violate Condition~2, contrary to the hypothesis on \(i\).

It follows that \(\sigma(j)=\ell\in\mathcal{L}\).
Since \(\mathbf{M}_{i,j}=\mathbf{C}_{i,\ell}\ne0\) and \(i\ne j\), we have \(i\in\mathrm{ch}^*(\ell)\setminus\{j\}\).
The pair \((j,\ell)\) violates Condition~1 by part~(ii) of the lemma.
The hypothesis on the edge \(k\to i\) therefore gives \(\{i,k\}\cap S_j=\varnothing\).
Since the support of row \(j\) of \(\widetilde{\mathbf{R}}\) is \(S_j\), both \(\widetilde{\mathbf{R}}_{j,i}\) and \(\widetilde{\mathbf{R}}_{j,k}\) vanish.
This proves the claim.

Taking \(h=i\) first, we obtain
\[
    1=\mathbf{R}_{i,i}
      =\mathbf{M}_{i,i}\gamma_i\widetilde{\mathbf{R}}_{i,i}
      =\mathbf{M}_{i,i}\gamma_i.
\]
Taking \(h=k\) then gives \(\mathbf{R}_{i,k}=\mathbf{M}_{i,i}\gamma_i\widetilde{\mathbf{R}}_{i,k}
=\widetilde{\mathbf{R}}_{i,k}\).
Thus, outside the exceptional set of original parameters described above, every observationally equivalent model assigns the same value to \(\mathbf{D}_{i,k}\).
This proves the asserted generic identifiability.
\end{proof}

 \section{Proofs of the Gaussian Case}
 \label{app: proof gaussian case}

Since the components of $\mathbf{N}$ are jointly independent, zero-mean Gaussian random variables with nonzero variances, the random vector $\mathbf{V} = \mathbf{B} \mathbf{N}$ is also jointly Gaussian with mean zero.
Let $\mathbf{\Sigma}$ and $\mathbf{\Omega}$ denote the covariance matrices of $\mathbf{V}$ and $\mathbf{N}$, respectively.
Thus, $\mathbf{V} \sim \mathcal{N}(\mathbf{0}, \mathbf{\Sigma})$.
We further denote the precision matrix of $\mathbf{V}$ by $\mathbf{\Theta} = \mathbf{\Sigma}^{-1}$.

Based on \Cref{asm: invertibility} and the relation $\mathbf{V} = \mathbf{B} \mathbf{N}$, we have $\mathbf{\Sigma} = \mathbf{B} \mathbf{\Omega} \mathbf{B}^{\top}$. 
Since $\mathbf{B} = \left( \mathbf{I} - \mathbf{A} \right)^{-1}$, it follows that
\begin{equation}
\label{eq: precision matrix equation}
    \mathbf{\Theta} = (\mathbf{I} - \mathbf{A})^{\top} \mathbf{\Omega}^{-1} (\mathbf{I} - \mathbf{A}).
\end{equation}

With infinitely many samples of $\mathbf{V}$, the covariance matrix $\mathbf{\Sigma}$, and hence the precision matrix $\mathbf{\Theta}$, can be recovered exactly at the population level.
Therefore, the identification problem reduces to characterizing all pairs $(\mathbf{A}',\mathbf{\Omega}')$ that satisfy 
$
    \mathbf{\Theta} = (\mathbf{I} - \mathbf{A}')^{\top} (\mathbf{\Omega}')^{-1} (\mathbf{I} - \mathbf{A}'),
$
for the same precision matrix $\mathbf{\Theta}$.
To characterize all possible alternatives to a fixed $\mathbf{A}$ across noise covariances, we allow both $\boldsymbol{\Omega}$ and $\boldsymbol{\Omega}'$ to vary in the proof below. 
The common precision matrix may therefore depend on $\mathbf{A}'$.

Since the components of $\mathbf{N}$ are jointly independent, $\mathbf{\Omega}$ is diagonal. 
Consequently, we write $\mathbf{\Omega} = \operatorname{diag}(\frac{1}{\gamma_1}, \cdots, \frac{1}{\gamma_p})$ where $\gamma_i > 0$ for all $i \in \{1, \cdots, p\}$.

Substituting this parameterization of $\mathbf{\Omega}$ into \cref{eq: precision matrix equation}, we obtain,
\begin{equation}
\label{eq: indices equation of precision matrix}
    \begin{cases}
        \mathbf{\Theta}_{i,i} = \gamma_i - 2 \mathbf{A}_{i,i} \gamma_i + \Sigma_{k} \gamma_k \mathbf{A}_{k, i}^2, \quad &\forall i, \\
        \mathbf{\Theta}_{i,j} = -\gamma_j \mathbf{A}_{j,i} -\gamma_i \mathbf{A}_{i, j} + \Sigma_{k} \gamma_k \mathbf{A}_{k, i} \mathbf{A}_{k, j}, \quad &\forall i \neq j.
    \end{cases}
\end{equation}

\vspace{4mm}
\begin{proof}[Proof of \Cref{thm: non-identifiability of gaussian case}]
    Without loss of generality, we label the nodes according to their order along the cycle. 
    Thus, the nonzero entries of $\mathbf{A}$ are $\{ \mathbf{A}_{1,2}, \cdots, \mathbf{A}_{p-1,p}, \mathbf{A}_{p,1} \}$.
    Throughout the proof, we use cyclic indexing.
    In particular, when $i = p$, the index $(i, i+1)$ denotes $(p, 1)$, and when $i = 1$, the index $(i-1, i)$ also denotes $(p, 1)$.    

    Our goal is to characterize all weighted adjacency matrices $\mathbf{A}'$ with the same support as $\mathbf{A}$ for which there exist positive parameters $\gamma_1, \cdots, \gamma_p$ and $\gamma'_1, \cdots, \gamma'_p$ such that $\mathbf{A}$ and  $\mathbf{A}'$ induce the same precision matrix.
    Equivalently, we require $\mathbf{\Theta}'_{i,j} = \mathbf{\Theta}_{i,j}$ for all $i, j \in \{1, \cdots, p\}$,
    where $\mathbf{\Theta}'$ is obtained from $\mathbf{A}'$ and $\gamma'_1, \cdots, \gamma'_p$ through \cref{eq: indices equation of precision matrix}.

    Equating the corresponding entries of the two precision matrices using \cref{eq: indices equation of precision matrix}, we obtain
    \begin{equation}
    \label{eq: equality of precision matrix}
        \begin{cases}
            \gamma_i - 2 \mathbf{A}_{i,i} \gamma_i + \Sigma_{k} \gamma_k \mathbf{A}_{k, i}^2
            =
            \gamma'_i - 2 \mathbf{A}'_{i,i} \gamma'_i + \Sigma_{k} \gamma'_k (\mathbf{A}'_{k, i})^2
            , \quad &\forall i, \\
            -\gamma_j \mathbf{A}_{j,i} -\gamma_i \mathbf{A}_{i, j} + \Sigma_{k} \gamma_k \mathbf{A}_{k, i} \mathbf{A}_{k, j}
            =
            -\gamma'_j \mathbf{A}'_{j,i} -\gamma'_i \mathbf{A}'_{i, j} + \Sigma_{k} \gamma'_k \mathbf{A}'_{k, i} \mathbf{A}'_{k, j}
            , \quad &\forall i \neq j.
        \end{cases}
    \end{equation}

    For the single-cycle graph considered here, and for $p > 2$ the \cref{eq: equality of precision matrix} simplifies to
    \begin{equation}
    \label{eq: simple cycle equality of precision matrix}
        \begin{cases}
            \gamma_i + \mathbf{A}_{i-1, i}^2 \gamma_{i-1} 
            = 
            \gamma'_i + (\mathbf{A}'_{i-1, i})^2 \gamma'_{i-1}
            , \quad &\forall i, \\
            \mathbf{A}_{i, i+1} \gamma_i 
            = 
            \mathbf{A}'_{i, i+1} \gamma'_i
            , \quad &\forall i.
        \end{cases}
    \end{equation}
    Here and throughout, the indices are interpreted cyclically.
    
    Using the second set of equalities in \cref{eq: simple cycle equality of precision matrix}, we have
    \begin{equation*}
        \gamma_i' = \gamma_i \frac{\mathbf{A}_{i, i+1}}{\mathbf{A}'_{i, i+1}} 
        \quad \forall i.
    \end{equation*}
    Substituting this relation into the first set of equalities in \cref{eq: simple cycle equality of precision matrix} yields
    \begin{equation*}
        \gamma_i + \mathbf{A}_{i-1, i}^2 \gamma_{i-1} 
        =
        \gamma_i \frac{\mathbf{A}_{i, i+1}}{\mathbf{A}'_{i, i+1}} + \gamma_{i-1} \mathbf{A}_{i-1, i} \mathbf{A}'_{i-1, i} 
        , \quad \forall i.
    \end{equation*}
    Rearranging, we obtain
    \begin{equation}
    \label{eq: simple cycle equality without gamma prime}
        \gamma_i \mathbf{A}_{i, i+1} \frac{\mathbf{A}'_{i, i+1} - \mathbf{A}_{i, i+1}}{\mathbf{A}'_{i, i+1} \mathbf{A}_{i, i+1}} 
        = 
        \gamma_{i-1} \mathbf{A}_{i-1, i} (\mathbf{A}'_{i-1, i} - \mathbf{A}_{i-1, i})
        , \quad \forall i.
    \end{equation}
    
    Since $\gamma_i > 0$ and $\gamma'_i> 0$, the second set of equalities in \cref{eq: simple cycle equality of precision matrix} implies that $\mathbf{A}_{i, i+1}$ and $\mathbf{A}'_{i, i+1}$ have the same sign.
    Hence, $\mathbf{A}_{i, i+1} \mathbf{A}'_{i, i+1} > 0$ for all $i$.

    Moreover, if there exists an index $i$ such that $\mathbf{A}'_{i, i+1} = \mathbf{A}_{i, i+1}$, then \cref{eq: simple cycle equality without gamma prime} implies $\mathbf{A}'_{i-1, i} = \mathbf{A}_{i-1, i}$.
    Applying the same argument recursively around the cycle yields $\mathbf{A}'_{j, j+1} = \mathbf{A}_{j, j+1}$ for every $j$, and therefore $\mathbf{A}' = \mathbf{A}$.

    Suppose now that $\mathbf{A}'_{i, i+1} \neq \mathbf{A}_{i, i+1}$ for every $i$.
    Multiplying \cref{eq: simple cycle equality without gamma prime} over all $i \in \{1, \cdots, p\}$ and canceling the common nonzero factors yields, $\prod_{i} \mathbf{A}_{i, i+1} \mathbf{A}'_{i, i+1} = 1$.   
    Moreover, \cref{eq: simple cycle equality without gamma prime} can be rewritten as 
    \begin{equation*}
    \gamma_i 
    = 
    \gamma_{i-1} \mathbf{A}_{i-1, i} \mathbf{A}'_{i, i+1} 
    \frac{\mathbf{A}'_{i-1, i} - \mathbf{A}_{i-1, i}}{\mathbf{A}'_{i, i+1} - \mathbf{A}_{i, i+1}}, 
    \quad \forall i
    .
    \end{equation*}
    
    Because $\gamma_i > 0$ and $\gamma_{i-1} > 0$, the right-hand side must be positive ($\mathbf{A}_{i-1, i} \mathbf{A}'_{i, i+1}  \frac{\mathbf{A}'_{i-1, i} - \mathbf{A}_{i-1, i}}{\mathbf{A}'_{i, i+1} - \mathbf{A}_{i, i+1}} > 0$ for every $i$).
    Together with $\mathbf{A}_{i, i+1} \mathbf{A}'_{i, i+1} > 0$, this implies that $\mathbf{A}_{i, i+1} (\mathbf{A}'_{i, i+1} - \mathbf{A}_{i, i+1})$ has the same sign for every $i$.

    Therefore, any nontrivial alternative $\mathbf{A}'\neq\mathbf{A}$ must satisfy the following three conditions:
    \begin{enumerate}
        \item $\mathbf{A}_{i, i+1} \mathbf{A}'_{i, i+1} > 0$ for every $i$,
        \item $\prod_{i} \mathbf{A}_{i, i+1} \mathbf{A}'_{i, i+1} = 1$,
        \item The sign of $\mathbf{A}_{i, i+1} (\mathbf{A}'_{i, i+1} - \mathbf{A}_{i, i+1})$ must be the same for all $i$.
    \end{enumerate}
    Conversely, suppose that a nontrivial alternative $\mathbf{A}'$ satisfies these conditions. 
    Choose $\gamma_1>0$ and construct the remaining noise precisions using the recursion above. 
    The sign condition ensures positivity, and the product condition ensures consistency around the cycle. 
    Setting $\gamma_i'=\gamma_i \frac{A_{i,i+1}}{A_{i,i+1}'}$ then gives positive noise precisions satisfying \cref{eq: simple cycle equality of precision matrix}.

    For any such matrix $\mathbf{A}'$, define $x_i := \vert \mathbf{A}'_{i, i+1} \vert$ for every $i$.
    Since $\mathbf{A}'_{i, i+1}$ and $\mathbf{A}_{i, i+1}$ have the same sign, we may write 
    \begin{equation*}
    \mathbf{A}'_{i, i+1} = \mathrm{sign}(\mathbf{A}_{i, i+1}) x_i.
    \end{equation*}
    The three conditions above then become 
    \begin{equation*}
    \prod_i x_i  \vert \mathbf{A}_{i, i+1} \vert = 1,
    \end{equation*}
    together with either
    \begin{equation*}
        x_i > \vert \mathbf{A}_{i, i+1} \vert \quad \forall i,
    \end{equation*}
    or
    \begin{equation*}
        0 < x_i < \vert \mathbf{A}_{i, i+1} \vert \quad \forall i.
    \end{equation*}


     Therefore, if $\prod_i \vert \mathbf{A}_{i, i+1} \vert = 1$, there is no choice of $x_1, \cdots, x_p$ satisfying the above conditions, and hence $\mathbf{A}$ is uniquely  identifiable.
     
     Otherwise, there are infinitely many observationally equivalent matrices $\mathbf{A}'$, characterized as follows:
     \begin{equation*}
        \begin{cases}
            \text{If } \prod_{i} \vert \mathbf{A}_{i, i+1} \vert > 1: 
            \quad 
            &\mathbf{A}'_{i, i+1} = \mathrm{sign}(\mathbf{A}_{i, i+1}) x_i,
            \\  &\quad \text{ s.t. } \quad
            \prod_{i} x_i \vert \mathbf{A}_{i, i+1} \vert = 1,
            \quad 
            0 < x_i < \vert \mathbf{A}_{i, i+1} \vert 
            \quad \forall i, \\
            \text{If } \prod_{i} \vert \mathbf{A}_{i, i+1} \vert < 1: 
            \quad
            &\mathbf{A}'_{i, i+1} = \mathrm{sign}(\mathbf{A}_{i, i+1}) x_i,
            \\  &\quad \text{ s.t. } \quad
            \prod_{i} x_i \vert \mathbf{A}_{i, i+1} \vert = 1,
            \quad
            \vert \mathbf{A}_{i, i+1}  \vert < x_i 
            \quad \forall i, \\
            \text{If } \prod_{i} \vert \mathbf{A}_{i, i+1} \vert = 1: 
            \quad 
            &\mathbf{A}'_{i, i+1} = \mathbf{A}_{i, i+1}
            \quad \forall i.
        \end{cases}
    \end{equation*}

    We now consider the case $p = 2$, for which \cref{eq: equality of precision matrix} takes a different form.
    In this case, we obtain
    \begin{equation}
    \label{eq: n=2 equality equations}
        \begin{cases}
            \gamma_1 + \gamma_2 \mathbf{A}_{2,1}^2
            =
            \gamma'_1 + \gamma'_2 (\mathbf{A}'_{2,1})^2
            ,\\
            \gamma_2 + \gamma_1 \mathbf{A}_{1,2}^2
            =
            \gamma'_2 + \gamma'_1 (\mathbf{A}'_{1,2})^2
            ,\\
            -\gamma_1 \mathbf{A}_{1,2} -\gamma_2 \mathbf{A}_{2,1}
            =
            -\gamma'_1 \mathbf{A}'_{1,2} -\gamma'_2 \mathbf{A}'_{2,1}
            .
        \end{cases}
    \end{equation}
    We distinguish two cases according to whether $\left( \mathbf{A}'_{2,1} \mathbf{A}'_{1,2} \right)^2 = 1$.
    
    \textbf{Case 1}: Suppose that $\left( \mathbf{A}'_{2,1} \mathbf{A}'_{1,2} \right)^2 = 1$.

    Using the first two equations in \cref{eq: n=2 equality equations}, we obtain
    \begin{align*}
        (\mathbf{A}'_{1,2})^2 \left( \gamma_1 + \gamma_2 \mathbf{A}_{2,1}^2 \right)
        = 
        \gamma_2 + \gamma_1 \mathbf{A}_{1,2}^2,
    \end{align*}
    and therefore
    \begin{align*}
        \gamma_1 \left( (\mathbf{A}'_{1,2})^2 - \mathbf{A}_{1,2}^2 \right)
        =
        \gamma_2 \left( 1 - (\mathbf{A}'_{1,2})^2 \mathbf{A}_{2,1}^2 \right).
    \end{align*}
    
    Since $\gamma_1, \gamma_2 > 0$, the following alternatives hold:
    \begin{align*}
        \begin{cases}
            \text{If } (\mathbf{A}'_{1,2})^2 = \mathbf{A}_{1,2}^2 &\Longrightarrow
            (\mathbf{A}'_{2,1})^2 = \mathbf{A}_{2,1}^2 = \frac{1}{\mathbf{A}_{1,2}^2}
            ,\\
            \text{If } (\mathbf{A}'_{1,2})^2 > \mathbf{A}_{1,2}^2 &\Longrightarrow
            1 > (\mathbf{A}'_{1,2})^2 \mathbf{A}_{2,1}^2 
            \Longrightarrow
            (\mathbf{A}'_{2,1})^2 > \mathbf{A}_{2,1}^2 
            \Longrightarrow 
            1 > \mathbf{A}_{1, 2}^2 \mathbf{A}_{2,1}^2 
            , \\
            \text{If } (\mathbf{A}'_{1,2})^2 < \mathbf{A}_{1,2}^2 &\Longrightarrow
            1 < (\mathbf{A}'_{1,2})^2 \mathbf{A}_{2,1}^2 
            \Longrightarrow
            (\mathbf{A}'_{2,1})^2 < \mathbf{A}_{2,1}^2 
            \Longrightarrow 
            1 < \mathbf{A}_{1, 2}^2 \mathbf{A}_{2,1}^2 
            .
        \end{cases}
    \end{align*}
    
    Consequently, in Case 1, the solution set consists of all $\mathbf{A}'_{2,1}$ and $\mathbf{A}'_{1,2}$ satisfying $\left( \mathbf{A}'_{2,1} \mathbf{A}'_{1,2} \right)^2 = 1$, together with the following sign restriction: if $\mathbf{A}_{2,1}$ and $\mathbf{A}_{1,2}$ are both negative, then $\mathbf{A}'_{2,1}$ and $\mathbf{A}'_{1,2}$ cannot both be positive, and conversely.
    Moreover,
    \begin{equation*}
        \begin{cases}
            \mathbf{A}_{2,1}^2 \mathbf{A}_{1,2}^2 = 1 \quad \Longrightarrow \quad
            (\mathbf{A}'_{1,2})^2 = \mathbf{A}_{1,2}^2
            ,\\
            \mathbf{A}_{2,1}^2 \mathbf{A}_{1,2}^2 > 1 \quad \Longrightarrow \quad
            \mathbf{A}_{1,2}^2 > (\mathbf{A}'_{1,2})^2 > \frac{1}{\mathbf{A}_{2,1}^2}
            ,\\
            \mathbf{A}_{2,1}^2 \mathbf{A}_{1,2}^2 < 1 \quad \Longrightarrow \quad
            \frac{1}{\mathbf{A}_{2,1}^2} > (\mathbf{A}'_{1,2})^2 > \mathbf{A}_{1,2}^2
            .
        \end{cases}
    \end{equation*}

    \textbf{Case 2}: Suppose that $\left( \mathbf{A}'_{2,1} \mathbf{A}'_{1,2} \right)^2 \neq 1$.

    Then the first two equations in \cref{eq: n=2 equality equations} uniquely determine $\gamma'_1$ and $\gamma'_2$ as
    \begin{align*}
        \gamma'_1 = 
        \frac{\left( \gamma_1 + \gamma_2 \mathbf{A}_{2,1}^2 \right) - (\mathbf{A}'_{2,1})^2 \left( \gamma_2 + \gamma_1 \mathbf{A}_{1,2}^2 \right)}{1 - \left( \mathbf{A}'_{2,1} \mathbf{A}'_{1,2} \right)^2},
    \end{align*}
    and
    \begin{align*}
        \gamma'_2 = 
        \frac{\left( \gamma_2 + \gamma_1 \mathbf{A}_{1,2}^2 \right) - (\mathbf{A}'_{1,2})^2 \left( \gamma_1 + \gamma_2 \mathbf{A}_{2,1}^2 \right)}{1 - \left( \mathbf{A}'_{2,1} \mathbf{A}'_{1,2} \right)^2}
        .
    \end{align*}
    Substituting these expressions into the third equation of \cref{eq: n=2 equality equations} gives
    \begin{align*}
        \gamma_1 \mathbf{A}_{1,2} + \gamma_2 \mathbf{A}_{2,1}
        &=
        \frac{
        \left( \gamma_1 + \gamma_2 \mathbf{A}_{2,1}^2 \right) \left( \mathbf{A}'_{1,2} - \mathbf{A}'_{2,1} (\mathbf{A}'_{1,2})^2 \right)
        +
        \left( \gamma_2 + \gamma_1 \mathbf{A}_{1,2}^2 \right) \left( \mathbf{A}'_{2,1} - \mathbf{A}'_{1,2} (\mathbf{A}'_{2,1})^2 \right)
        }{
        1 - \left( \mathbf{A}'_{2,1} \mathbf{A}'_{1,2} \right)^2
        }
        \\
        &=
        \frac{
        \mathbf{A}'_{1,2} \left( \gamma_1 + \gamma_2 \mathbf{A}_{2,1}^2 \right)
        +
        \mathbf{A}'_{2,1} \left( \gamma_2 + \gamma_1 \mathbf{A}_{1,2}^2 \right)
        }{
        1 + \mathbf{A}'_{2,1} \mathbf{A}'_{1,2} 
        }
        \\
        &= 
        \gamma_1 \frac{
        \mathbf{A}'_{1,2} + \mathbf{A}'_{2,1} \mathbf{A}_{1,2}^2 
        }{
        1 + \mathbf{A}'_{2,1} \mathbf{A}'_{1,2} 
        }
        + \gamma_2 \frac{
        \mathbf{A}'_{2,1}  + \mathbf{A}'_{1,2} \mathbf{A}_{2,1}^2
        }{
        1 + \mathbf{A}'_{2,1} \mathbf{A}'_{1,2} 
        }
    \end{align*}
    Equivalently, after rearranging terms, we obtain
    \begin{equation*}
        \gamma_1 \frac{
        \left( \mathbf{A}_{1,2} - \mathbf{A}'_{1,2} \right) \left( 1 -  \mathbf{A}_{1,2} \mathbf{A}'_{2,1} \right)
        }{
        1 + \mathbf{A}'_{2,1} \mathbf{A}'_{1,2} 
        }
        + \gamma_2 \frac{
        \left( \mathbf{A}_{2,1} - \mathbf{A}'_{2,1} \right) \left( 1 -  \mathbf{A}_{2,1} \mathbf{A}'_{1,2} \right)
        }{
        1 + \mathbf{A}'_{2,1} \mathbf{A}'_{1,2} 
        } 
        = 0.
    \end{equation*}

    Therefore, any pair $(\mathbf{A}'_{1,2},\mathbf{A}'_{2,1})$ satisfying this equation for some $\gamma_1, \gamma_2 > 0$, and for which the resulting $\gamma'_1$ and $\gamma'_2$ are also positive, gives a valid observationally equivalent solution.

    Since both $\mathbf I-\mathbf A$ and $\mathbf I-\mathbf A'$ are invertible $\mathbf A_{1,2}\mathbf A_{2,1}\ne1$. 
    Thus, the positivity constraints on $\gamma_1$, $\gamma_2$, $\gamma'_1$, and $\gamma'_2$ yield the following characterization of the solution set.
    \begin{itemize}

        \item If $\mathbf{A}_{1,2}\mathbf{A}_{2,1} = -1$, then the two possible families are  
        \begin{equation*}
             \vert \mathbf{A}'_{1,2} \vert > \vert \mathbf{A}_{1,2} \vert 
             \quad \text{ and } \quad
             \vert \mathbf{A}'_{2,1} \vert > \vert \mathbf{A}_{2,1} \vert,
        \end{equation*}
        or 
        \begin{equation*}
             \vert \mathbf{A}'_{1,2} \vert < \vert \mathbf{A}_{1,2} \vert
             \quad \text{ and } \quad
             \vert \mathbf{A}'_{2,1} \vert < \vert \mathbf{A}_{2,1} \vert.
        \end{equation*}

        \item If $\lvert\mathbf A_{1,2}\mathbf A_{2,1}\rvert\ne1$, the possible solutions are
        \begin{equation*}
            \mathbf{A}'_{1,2} = \mathbf{A}_{1,2}  
            \quad \text{ and } \quad 
            \mathbf{A}'_{2,1} = \mathbf{A}_{2,1},
        \end{equation*}
        or
        \begin{equation*}
            \mathbf{A}'_{1,2} = \frac{1}{\mathbf{A}_{2,1}}  
            \quad \text{ and } \quad
            \mathbf{A}'_{2,1} = \frac{1}{\mathbf{A}_{1,2}},
        \end{equation*}
        or any pair $\lvert\mathbf A'_{1,2}\mathbf A'_{2,1}\rvert\ne1$ satisfying 
        \begin{equation*}
            (\mathbf A_{1,2}-\mathbf A'_{1,2})
            (\mathbf A_{2,1}-\mathbf A'_{2,1})
            (1-\mathbf A_{1,2}\mathbf A'_{2,1})
            (1-\mathbf A_{2,1}\mathbf A'_{1,2})
            <0.
        \end{equation*}
    \end{itemize}

    Combining the two cases, we conclude that, for every choice of $\mathbf{A}_{1,2}$ and $\mathbf{A}_{2,1}$ there exist infinitely many pairs $(\mathbf{A}'_{1,2}, \mathbf{A}'_{2,1})$  
    that can each produce the same precision matrix as $\mathbf{A}$ under suitable choices of the noise covariances of both models.
    Hence, when $p=2$, no direct causal effect is identifiable.
    
    Together with the result for $p>2$, this proves that no direct causal effect is identifiable unless $p > 2$ and $ \prod_{i} \vert \mathbf{A}_{i, i+1} \vert = 1$.
\end{proof}

\section{Worked examples for the non-Gaussian case}
\label{app:worked-examples}

We illustrate \Cref{thm: identifiability of non-latent non-gaussian case}-\ref{thm: individual identifiability of latent non-gaussian case} on known graphs with independent non-Gaussian noises. 
Following \Cref{fig:latent-obstructions}, a filled node is observed, an open node is latent, and two arrows between a pair of nodes denote feedback. 
For an observed node $i$, write $S_i=\mathrm{pa}^{*}(i)\cup\{i\}$. 
In a fully observed graph this reduces to $S_i=\mathrm{pa}(i)\cup\{i\}$.

\tikzset{
  ce obs/.style={circle,draw=black,fill=black,minimum size=4.6pt,inner sep=0pt,outer sep=.65pt},
  ce lat/.style={circle,draw=black,fill=white,minimum size=5.5pt,inner sep=0pt,outer sep=.65pt},
  ce graph/.style={>=stealth,semithick,every label/.style={font=\small,inner sep=1.7pt}},
  ce arr/.style={->,shorten >=.7pt,shorten <=.5pt}
}

\subsection{Fully observed graphs}
\label{app:worked-observed}

\begin{figure}[htbp]
\centering
\begin{minipage}[b]{.48\linewidth}
\centering
\begin{tikzpicture}[ce graph]
  \node[ce obs,label=below left:$A$] (A) at (0,0) {};
  \node[ce obs,label=below right:$B$] (B) at (3.4,0) {};
  \node[ce obs,label=above right:$C$] (C) at (1.7,.65) {};
  \node[ce obs,label=above:$D$] (D) at (1.7,1.95) {};
  \draw[ce arr] (A) to[bend right=15] (B);
  \draw[ce arr] (B) -- (A);
  \draw[ce arr] (B) -- (C);
  \draw[ce arr] (C) -- (A);
  \draw[ce arr] (C) -- (D);
  \draw[ce arr] (D) -- (B);
  \draw[ce arr] (D) -- (A);
\end{tikzpicture}\par
\small (a) Intersecting cycles
\end{minipage}\hfill
\begin{minipage}[b]{.48\linewidth}
\centering
\begin{tikzpicture}[ce graph]
  \node[ce obs,label=below left:$X$] (X) at (0,0) {};
  \node[ce obs,label=below right:$Y$] (Y) at (3.1,0) {};
  \node[ce obs,label=above:$Z$] (Z) at (1.55,1.95) {};
  \draw[ce arr] (X) to[bend right=16] (Y);
  \draw[ce arr] (Y) -- (X);
  \draw[ce arr] (X) -- (Z);
  \draw[ce arr] (Y) -- (Z);
\end{tikzpicture}\par
\small (b) A feedback pair with a common child
\end{minipage}
\caption{Two applications of \Cref{thm: identifiability of non-latent non-gaussian case}. 
In (a), $A$ and $B$ have different augmented parent sets. 
In (b), $X$ and $Y$ have the same augmented parent set. 
The two effects into $Z$ are nevertheless globally identifiable.}
\label{fig:worked-observed}
\end{figure}
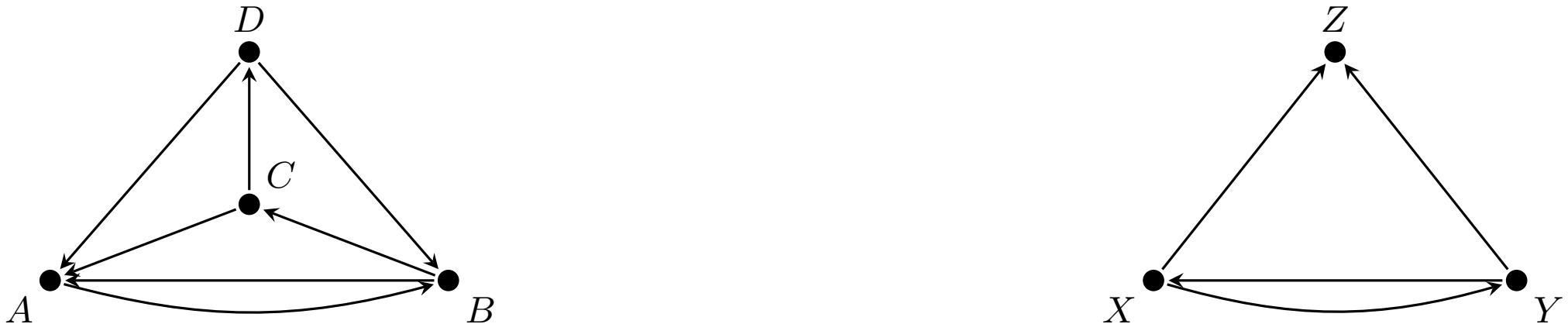

\paragraph{Intersecting cycles.}
\Cref{fig:worked-observed}(a) contains cycles of lengths two, three, and four. 
The augmented parent sets are
\[
 S_A=\{A,B,C,D\},\qquad S_B=\{A,B,D\},\qquad
 S_C=\{B,C\},\qquad S_D=\{C,D\}.
\]
Only $A$ and $B$ are joined by arrows in both directions. 
The edge $C\to A$ distinguishes the two sets, since $C\in S_A$ and $C\notin S_B$. 
Thus the equations for $A$ and $B$ cannot be exchanged while preserving the known graph. 
By \Cref{thm: identifiability of non-latent non-gaussian case}, all seven direct effects are globally identifiable.

\paragraph{Identifiable effects downstream of a feedback pair.}
In \Cref{fig:worked-observed}(b), $S_X=S_Y=\{X,Y\}$ and $S_Z=\{X,Y,Z\}$. 
By \Cref{thm: identifiability of non-latent non-gaussian case}, neither feedback coefficient is globally identifiable, whereas both effects into $Z$ are.
To see the ambiguity directly, consider
\[
 X=\tfrac12 Y+N_X,\qquad Y=\tfrac13 X+N_Y,\qquad
 Z=X+2Y+N_Z.
\]
Solving the second equation for $X$ and the first for $Y$ gives $X=3Y-3N_Y$ and $Y=2X-2N_X$. 
The new noises $-3N_Y,-2N_X,N_Z$ are again independent, and the same observed variables satisfy the new
equations. 
The feedback coefficients have changed from $(1/2,1/3)$ to $(3,2)$, while the coefficients of $X$ and $Y$ in the equation for $Z$ remain $1$ and $2$.

This example also illustrates what \Cref{alg: scc-columns} recovers. 
The source strongly connected component is $\{X,Y\}$. 
The two columns with a nonzero entry in row $X$ belong to this component. 
Removing them leaves the column of $N_Z$. 
Let $u,v$ be the two columns assigned to $\{X,Y\}$ in a population ICA output $\widetilde{\mathbf B}$. 
Writing $c$ and $d$ for the two coefficients into $Z$, we have
\[
 \widetilde{\mathbf B}_{Z,j}
   =c\,\widetilde{\mathbf B}_{X,j}
     +d\,\widetilde{\mathbf B}_{Y,j},\qquad j\in\{u,v\}.
\]
The $2\times2$ coefficient matrix is invertible because it is obtained from the mixing matrix of the $X,Y$ subsystem by permuting and rescaling its columns. 
Thus these two equations recover $(c,d)=(1,2)$ without having to decide which column belongs to $X$.

\subsection{Observed effects in the presence of a latent variable}
\label{app:worked-latent}

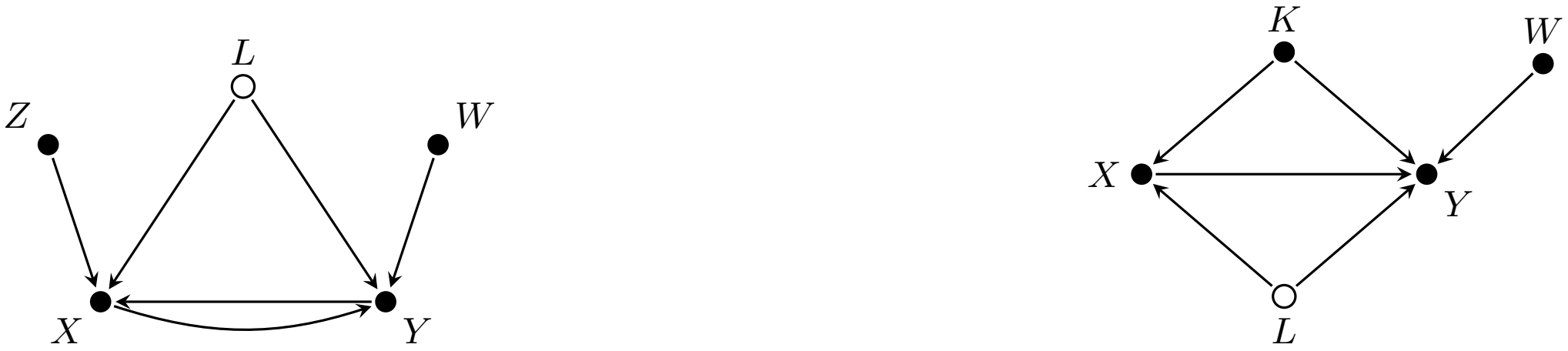
\begin{figure}[htbp]
\centering
\begin{minipage}[b]{.48\linewidth}
\centering
\begin{tikzpicture}[ce graph]
  \node[ce obs,label=below left:$X$] (X) at (0,0) {};
  \node[ce obs,label=below right:$Y$] (Y) at (2.45,0) {};
  \node[ce obs,label=above left:$Z$] (Z) at (-.45,1.35) {};
  \node[ce obs,label=above right:$W$] (W) at (2.9,1.35) {};
  \node[ce lat,label=above:$L$] (L) at (1.225,1.85) {};
  \draw[ce arr] (Z) -- (X);
  \draw[ce arr] (W) -- (Y);
  \draw[ce arr] (L) -- (X);
  \draw[ce arr] (L) -- (Y);
  \draw[ce arr] (X) to[bend right=18] (Y);
  \draw[ce arr] (Y) -- (X);
\end{tikzpicture}\par
\small (a) Confounded feedback
\end{minipage}\hfill
\begin{minipage}[b]{.48\linewidth}
\centering
\begin{tikzpicture}[ce graph]
  \node[ce obs,label=left:$X$] (X) at (0,0) {};
  \node[ce obs,label=below right:$Y$] (Y) at (2.45,0) {};
  \node[ce obs,label=above:$K$] (K) at (1.225,1.05) {};
  \node[ce obs,label=above:$W$] (W) at (3.45,.95) {};
  \node[ce lat,label=below:$L$] (L) at (1.225,-1.05) {};
  \draw[ce arr] (K) -- (X);
  \draw[ce arr] (K) -- (Y);
  \draw[ce arr] (W) -- (Y);
  \draw[ce arr] (L) -- (X);
  \draw[ce arr] (L) -- (Y);
  \draw[ce arr] (X) -- (Y);
\end{tikzpicture}\par
\small (b) Individual effects into $Y$
\end{minipage}
\caption{Applications of Theorems~\ref{thm: identifiability of latent non-gaussian case} and~\ref{thm: individual identifiability of latent non-gaussian case}. 
In (a), $Z$ and $W$ distinguish the two observed equations despite feedback and the common latent parent. 
In (b), the ambiguity between the sources at $X$ and $L$ can change the effect $X\to Y$, while the effect $W\to Y$ remains generically identifiable.}
\label{fig:worked-latent}
\end{figure}

Under \Cref{asm: no-observed-parents-of-latents}, $\mathbf D=\mathbf A_{o,o}$. 
For observed $j$ and latent $L$ with $\mathrm{de}_o(j)=\mathrm{de}_o(L)$, the remaining test
in Condition~1 of \Cref{thm: identifiability of latent non-gaussian case} is equivalent to asking whether $S_j\subseteq S_t$ for every $t\in\mathrm{ch}^{*}(L)\setminus\{j\}$.
Indeed, $t\in\mathrm{ch}^{*}(k)\cup\{k\}$ holds exactly when $k\in S_t$.
We use this formulation in both panels of \Cref{fig:worked-latent}.

\paragraph{All four observed effects are generically identifiable.}
In \Cref{fig:worked-latent}(a), the relevant sets are
\[
\begin{array}{c|c|c}
 j & S_j & \mathrm{de}_o(j) \\ \hline
 Z & \{Z\} & \{Z,X,Y\} \\
 W & \{W\} & \{W,X,Y\} \\
 X & \{Z,X,Y\} & \{X,Y\} \\
 Y & \{W,X,Y\} & \{X,Y\}
\end{array}
\qquad
 \mathrm{de}_o(L)=\mathrm{ch}^{*}(L)=\{X,Y\}.
\]
Only $X$ and $Y$ have the same observed descendants as $L$. 
For $(X,L)$, the required inclusion $S_X\subseteq S_Y$ fails because $Z\notin S_Y$.
For $(Y,L)$, the reverse inclusion fails because $W\notin S_X$. 
Thus Condition~1 holds. 
The pair $X,Y$ is the only observed feedback pair, and $S_X\ne S_Y$, so Condition~2 also holds. 
\Cref{thm: identifiability of latent non-gaussian case} therefore identifies the coefficients of $Z\to X$, $W\to Y$, $X\to Y$, and $Y\to X$ generically.

For a numerical illustration, take $Z=N_Z$, $W=N_W$, $L=N_L$, and
\[
 X=\tfrac12 Y+Z+L+N_X,\qquad Y=\tfrac13 X+W+L+N_Y.
\]
The mixing columns for $N_Z$ and $N_W$ are recognized by their nonzero entries in rows $Z$ and $W$, respectively. 
Restricted to rows $(X,Y)$, these columns are $(6/5,2/5)^{\top}$ and $(3/5,6/5)^{\top}$. 
A change in $N_Z$ reaches $Y$ through $X$, so the ratio $(2/5)/(6/5)=1/3$ recovers the coefficient of $X\to Y$. 
Likewise, the ratio $(3/5)/(6/5)=1/2$ in the $N_W$ column recovers the coefficient of $Y\to X$. 
Both ratios are invariant to the unknown ICA column scalings.
The same argument allows several latent nodes pointing to both $X$ and $Y$, with arbitrary edges among them under the standing assumptions, since each still has $\mathrm{de}_o(L)=\mathrm{ch}^{*}(L)=\{X,Y\}$.

\paragraph{One incoming effect remains identifiable when Condition~1 fails.}
\Cref{fig:worked-latent}(b) extends \Cref{fig:latent-obstructions}(a) by adding the parent $W$ of $Y$. 
Here $S_K=\{K\}$, $S_W=\{W\}$, $S_X=\{K,X\}$, and $S_Y=\{K,W,X,Y\}$. 
The only observed node with the same observed descendants as $L$ is $X$, and
\[
 \mathrm{de}_o(X)=\mathrm{de}_o(L)=\{X,Y\},\qquad
 \mathrm{ch}^{*}(L)\setminus\{X\}=\{Y\},\qquad S_X\subseteq S_Y .
\]
Thus $(X,L)$ violates Condition~1. 
There are no reciprocal observed edges, so Condition~2 holds. 
For $W\to Y$, we have $\{Y,W\}\cap S_X=\varnothing$. 
\Cref{thm: individual identifiability of latent non-gaussian case} therefore identifies $\mathbf D_{Y,W}$ generically.
The same theorem identifies $\mathbf D_{X,K}$, since the target $X$ does not belong to $\mathrm{ch}^{*}(L)\setminus\{X\}$.

To see what happens to the other two effects, take $K=N_K$, $W=N_W$ and $L=N_L$. 
In a second model use $L'=N_X$ as the latent variable and $N'_X=N_L$ as the noise of $X$. 
Compare the equations
\[
\begin{array}{r@{\quad}l@{\qquad}l}
\text{Original model} & X=K+L+N_X, & Y=X+3K+2W+L+N_Y,\\
\text{Second model}   & X=K+L'+N'_X, & Y=2X+2K+2W-L'+N_Y.
\end{array}
\]
Substitution gives the same observed variables for every realization.
Both models have the depicted graph and independent noises, yet the coefficient of $X\to Y$ changes from $1$ to $2$ and that of $K\to Y$ from $3$ to $2$. 
The ambiguity persists for generic weights. 
If $X=\alpha K+uL+N_X$ and $Y=\beta X+\delta K+\eta W+vL+N_Y$, setting $L'=N_X$ and $N'_X=uL$ takes the coefficients of $X$ and $K$ in the $Y$ equation to $\beta+v/u$ and $\delta-\alpha v/u$, respectively. 
Both change and remain nonzero outside a proper algebraic subset.

\section{Stability in Gaussian cycle models}
\label{app:gaussian-stability}

\Cref{thm: non-identifiability of gaussian case} assumes that $\mathbf I-\mathbf A$ is invertible. 
We now consider the additional restriction $\rho(\mathbf A)<1$, where $\rho$ denotes the spectral radius. 
As in \Cref{sec: gaussian case}, write $a_i=\mathbf A_{i,i+1}$ with cyclic indexing, and let $c=\prod_{i=1}^{p}a_i$ be the signed product. 
The characteristic polynomial of a weighted directed cycle is $\lambda^p-c$. 
Hence
\[
  \det(\mathbf I-\mathbf A)=1-c,\qquad
  \rho(\mathbf A)=|c|^{1/p}.
\]
In particular, the exceptional case $|c|=1$ in \Cref{thm: non-identifiability of gaussian case} is admissible only for $c=-1$ and lies on the boundary of strict stability.

\begin{proposition}[Stability and identifiability.]
Consider a fully observed linear Gaussian model on a known directed cycle with independent noises of unknown positive variances. 
Within the class of models satisfying $\rho(\mathbf A)<1$, every edge coefficient is globally identifiable if $p\ge3$. 
If $p=2$, every stable model admits a continuum of stable models with the same observational distribution in which both edge coefficients vary.
\end{proposition}

\begin{proof}
Suppose first that $p\ge3$ and that $(\mathbf A,\boldsymbol\Omega)$ and $(\mathbf A',\boldsymbol\Omega')$ induce the same observational distribution. 
Write $\gamma_i=(\boldsymbol\Omega^{-1})_{i,i}$ and $a'_i=\mathbf A'_{i,i+1}$. 
Equating the entries of the common precision matrix and eliminating the alternative noise precisions, as in Appendix~\ref{app: proof gaussian case},
gives
\[
  \gamma_i\frac{a'_i-a_i}{a'_i}
    =\gamma_{i-1}a_{i-1}(a'_{i-1}-a_{i-1}),\qquad i\in[p].
\]
If one difference vanishes, all differences vanish by this recursion.
Otherwise, multiplication around the cycle and cancellation give $\prod_i a_i a'_i=1$. 
Therefore any distinct alternative satisfies
\[
      \rho(\mathbf A')=\rho(\mathbf A)^{-1}.
\]
If $\mathbf A$ is stable, every distinct alternative is unstable.
Thus the observational distribution determines $\mathbf A$ uniquely within the stable class. 
It also determines $\boldsymbol\Omega=(\mathbf I-\mathbf A)\boldsymbol\Sigma (\mathbf I-\mathbf A)^{\top}$.

For $p=2$, write $a=\mathbf A_{1,2}$, $b=\mathbf A_{2,1}$, and fix an observational covariance $\boldsymbol\Sigma=\left(\begin{smallmatrix}u&w\\ w&v\end{smallmatrix}\right)\succ0$.
The two residuals $V_1-aV_2$ and $V_2-bV_1$ are independent precisely
when their covariance vanishes, that is, when
\[
 w-bu-av+ab w=0,\qquad\text{or equivalently}\qquad
 b=b(a):=\frac{w-av}{u-aw}.
\]
The denominator cannot vanish at a solution, since simultaneous vanishing of $u-aw$ and $w-av$ would imply $uv=w^2$. 
Furthermore, $b'(a)=(w^2-uv)/(u-aw)^2<0$. 
In a neighborhood of any stable solution with nonzero edges, both coefficients remain nonzero and $|ab(a)|<1$.
Throughout this neighborhood the residual covariance $(\mathbf I-\mathbf A)\boldsymbol\Sigma(\mathbf I-\mathbf A)^{\top}$ is diagonal and positive definite. 
Each value of $a$ therefore gives a stable model with the same Gaussian law, and $b(a)$ varies with $a$.
\end{proof}

\subsection{A cycle with downstream variables.}
The ambiguity of an isolated cycle can also occur in a larger fully observed graph. 
Let $C$ induce a simple directed cycle with no incoming edges from $H=\mathcal V\setminus C$. 
The equations for $C$ then form an autonomous subsystem. 
Keeping the remaining equations and noise laws fixed gives
\[
 \mathbf V_H=(\mathbf I-\mathbf A_{H,H})^{-1}
       (\mathbf A_{H,C}\mathbf V_C+\mathbf N_H),\qquad
       \mathbf N_H\perp\!\!\!\perp\mathbf V_C.
\]
The conditional law of $\mathbf V_H$ given $\mathbf V_C$ is therefore the same for any two parameterizations inducing the same law on $C$.
They consequently induce the same full observational law, even if $H$ contains additional cycles. 
Generic choices of the downstream coefficients avoid cancellations in both models, as required by \Cref{asm: faithfulness}. 
If stability is imposed on the full graph, its block triangular form requires both diagonal blocks to be stable, so the distinction between two-node and longer cycles applies to $C$ as well. 

\end{document}